\pdfoutput=1
\documentclass[10pt,twocolumn,letterpaper]{article}
\usepackage[pagenumbers]{cvpr}
\usepackage{times,latexsym}
\usepackage[T1]{fontenc}
\usepackage[utf8]{inputenc}
\usepackage{microtype}
\usepackage{graphicx,amsmath,amssymb,booktabs,multirow,array,xcolor,colortbl}
\usepackage{placeins}

\makeatletter
\renewcommand{\@maketitle}{%
  \newpage
  \vspace*{-0.25in}%
  \def\@makefnmark{\@textsuperscript{\normalfont\@thefnmark}}%
  \begin{center}%
    {\Large \bf \@title \par}%
    \vspace*{12pt}%
    {\large
      \lineskip .5em
      \begin{tabular}[t]{c}%
        \@author
      \end{tabular}\par}%
    \vspace*{8pt}%
  \end{center}%
}
\makeatother
\graphicspath{{figures/}}
\newcommand{\scout}{SCOUT-OPD}

\providecommand{\nolinenumbers}{}

\definecolor{spotrow}{RGB}{234,242,251}
\definecolor{macrotint}{RGB}{236,248,237}
\newcommand{\SpotTableFont}{\fontsize{7.1}{8.3}\selectfont}

\definecolor{cvprblue}{rgb}{0.21,0.49,0.74}
\usepackage{xr-hyper}
\usepackage[breaklinks,colorlinks,allcolors=cvprblue]{hyperref}

\title{Beyond Teacher Preference:\\Adapting On-Policy Distillation to Student Capability}
\author{%
  \textbf{Ling Dai}\textsuperscript{1}\kern0.5pt\thanks{~Equal contribution.},~
  \textbf{Le Chen}\textsuperscript{2}\kern0.5pt\footnotemark[1],~
  \textbf{Tianyi Zhao}\textsuperscript{1},~
  \textbf{Qingpeng Du}\textsuperscript{3},~
  \textbf{Lei Sun}\textsuperscript{1}\kern0.5pt\thanks{~Corresponding author.},~
  \textbf{Chao Feng}\textsuperscript{1}\\[5pt]
  \normalsize \textsuperscript{1}ByteDance\quad
  \textsuperscript{2}Sun Yat-sen University\quad
  \textsuperscript{3}Tsinghua University\\[4pt]
  \normalsize Code: \url{https://github.com/ddll8/SCOUT-OPD}
}

\begin{document}
\newcommand{\name}{{\it SCOUT-OPD}}

\newcommand{\dl}[1]{#1}
\newcommand{\cl}[1]{#1}

\renewcommand{\figureautorefname}{Fig.}
\renewcommand{\equationautorefname}{Eq.}
\renewcommand{\tableautorefname}{Tab.}
\renewcommand{\sectionautorefname}{\S}
\renewcommand{\subsectionautorefname}{\S}
\renewcommand{\subsubsectionautorefname}{\S}

\raggedbottom
\maketitle

\begin{abstract}

\dl{
On-policy distillation (OPD) trains a student on its own trajectories using dense, token-level supervision from the teacher.
However, the teacher's next-token preferences are not always reliable learning targets, as top-ranked teacher tokens sometimes lead toward incorrect final answers.
To investigate this problem, we conduct an empirical analysis of vanilla OPD and show that lower-ranked teacher tokens sometimes yield higher performance, particularly at prefixes with high student entropy and low KL divergence between student and teacher.
To address this, we propose \name{}, which performs OPD using
\underline{\textbf{s}}tudent \underline{\textbf{c}}ontinuation
\underline{\textbf{o}}utcomes for \underline{\textbf{u}}ncertainty-aware
\underline{\textbf{t}}arget correction.
At selected prefixes, we tilt the teacher's target distribution toward tokens with higher estimated continuation success rates.
We evaluate \name{} across six mathematical reasoning benchmarks using a Qwen3-8B teacher. 
Our method achieves absolute gains of 2.95\%, 4.20\%, and 4.66\% in macro Pass@8 over vanilla OPD across the 0.6B, 1.7B, and 4B Qwen3 students, respectively.
Beyond text-based reasoning, \name{} also improves accuracy over vanilla OPD on visual reasoning benchmarks, including MathVista, MathVerse, and DynaMath.
Moreover, our method achieves high efficiency by correcting only $\sim$0.004\% of tokens, reducing training cost by 2.0--7.6$\times$ compared with three outcome-corrected OPD baselines.
These results demonstrate that \name{} enables effective and computationally efficient on-policy distillation.

}
\end{abstract}

\begin{figure}[!t]
\centering
\includegraphics[width=\columnwidth]{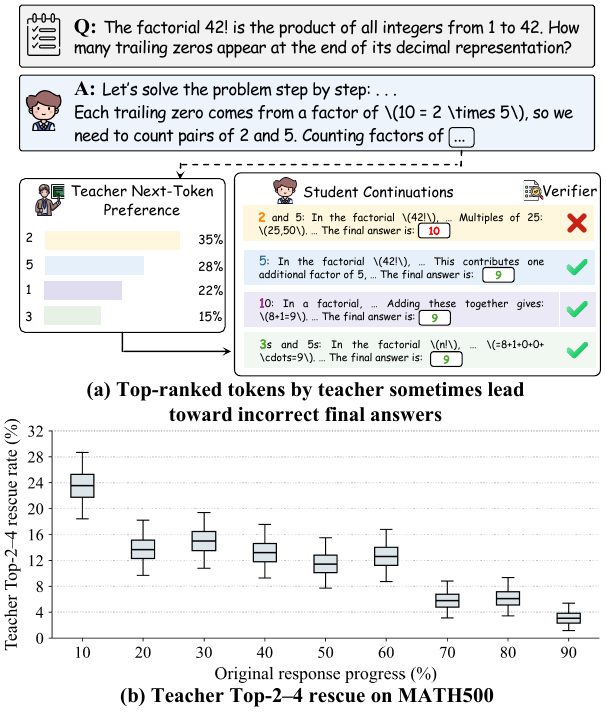}
\caption{\textbf{Mismatch between teacher preference and student continuation outcome.} (a) A teacher-preferred token  sometimes leads to a failed student continuation while lower-ranked candidates succeed. (b) Replacing the teacher Top-1 token with a Top-2--4 candidate rescues a substantial fraction of failures on MATH500.
}
\label{fig:motivation}
\end{figure}

\begin{figure*}[!t]
\centering
\includegraphics[width=\textwidth]{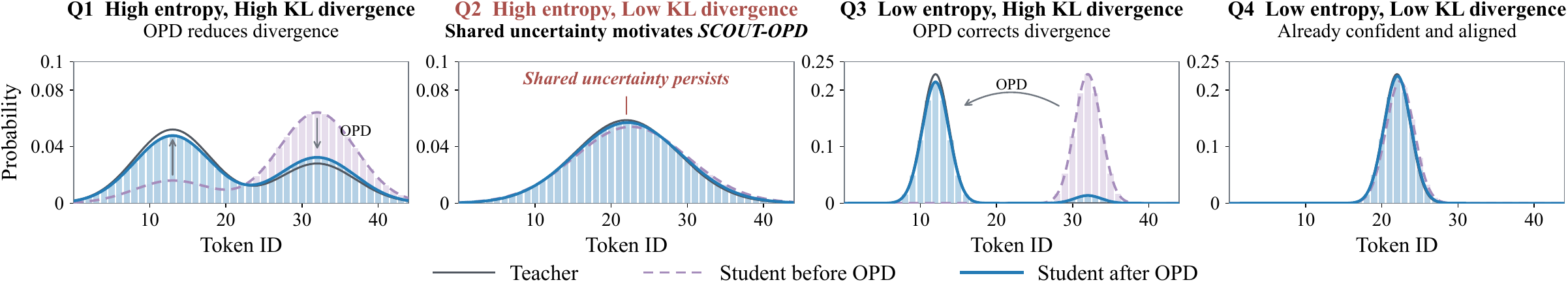}
\caption{\textbf{Mechanistic analysis of on-policy distillation.} Illustrative distributions contrast four prefix regimes defined by student entropy $H_S$ and student--teacher KL divergence $G$. Vanilla OPD drives alignment in Q1 and Q3, while Q4 is already confident and aligned. In Q2, close distributions retain shared uncertainty, motivating outcome-based target correction in \name{}.}
\label{fig:analysis_2}
\end{figure*}

\section{Introduction}
\label{sec:intro}
\dl{
On-policy distillation (OPD) trains a student model on its own generated trajectories under token-level supervision from a teacher \cite{agarwal2024policy,yang2025qwen3,xiao2026mimo,zeng2026glm}. In OPD, the student aligns with the teacher's next-token distributions on student-generated prefixes by minimizing reverse KL divergence. This approach provides supervision at states the student actually visits, mitigating the distribution shift associated with off-policy distillation \cite{agarwal2024policy,ross2011dagger}. It also supplies denser learning signals than reinforcement learning with sparse, terminal outcome rewards \cite{xiao2026mimo}. Consequently, OPD has been widely adopted for capability transfer and integration in large language models \cite{yang2025qwen3,zeng2026glm,ma2026mopd} and recently extended to multimodal reasoning \cite{qiu2026opd}.

Despite these advantages, OPD implicitly treats teacher-preferred tokens as reliable learning targets. In \autoref{fig:motivation}(a), a teacher-preferred token can yield a failed student continuation whereas lower-ranked candidates succeed, so matching teacher probabilities does not necessarily improve the student success rate \cite{jin2026entropy,li2026rethinking,hou2026uni, stanton2021distillation}.
Recent approaches therefore incorporate trajectory- or span-level outcome signals to refine teacher supervision \cite{opdvr,gcopd,r2opd,hou2026uni},
with SPOT \cite{spot} further calibrating local targets at a shared prefix via student continuations.
However, it remains unclear when teacher preferences fail to reflect student continuation success across alignment regimes, and to what extent noisy estimates from few continuations should alter the teacher prior.

To investigate these problems, we conduct a token-level empirical analysis of teacher preferences and student continuation outcomes on MATH500 \cite{math,lightman2023lets}.
Examining nine progress positions along base-student responses (\autoref{fig:motivation}(b)), we find that replacing the teacher Top-1 token with a Top-2--4 candidate rescues up to $23.6\%$ of failed Top-1 branches, exposing a preference--capability mismatch.
We further partition prefixes into Q1--Q4 by student entropy and student--teacher KL divergence (\autoref{fig:analysis_2}).
Mechanistically, vanilla OPD drives alignment under high divergence (Q1, Q3) while Q4 is already confident and aligned; in contrast, high-entropy, low-divergence Q2 retains shared uncertainty across dispersed candidates where the reverse-KL signal is weak.
Evaluating a vanilla-OPD student across Q1--Q4 (\autoref{fig:top1_top2_outcomes}), we find that while teacher preference is reliable in Q4 ($40.2\%$ vs.\ $14.2\%$), Top-1's lead over Top-2 narrows in Q1 and Q3 and virtually vanishes in Q2 ($16.8\%$ vs.\ $16.6\%$), leaving Q2 as the priority for outcome calibration.

Motivated by these findings, we propose \name{} (\autoref{fig:method}), which performs on-policy distillation using \underline{\textbf{s}}tudent \underline{\textbf{c}}ontinuation \underline{\textbf{o}}utcomes for \underline{\textbf{u}}ncertainty-aware \underline{\textbf{t}}arget correction, adapting the calibration of local teacher priors to the statistical reliability of the continuation evidence.
Specifically, \name{} selects high-entropy, low-divergence (Q2) prefixes across the batch and evaluates the teacher's top candidates via student continuations (\ie outcome scouting). It then tilts the teacher prior toward candidates with higher empirical success rates, while using confidence intervals under a local risk budget to shrink noisy corrections. Finally, the calibrated targets are integrated into the original student trajectory through an exact sparse reverse-KL update.

We evaluate \name{} across six mathematical reasoning benchmarks using a Qwen3-8B \cite{yang2025qwen3} teacher and Qwen3-0.6B, 1.7B, and 4B students.
\name{} achieves the highest macro Avg@8 and Pass@8 among all compared methods at every scale, improving macro Avg@8 by 1.69, 1.74, and 2.13 percentage points (pp) and Pass@8 by 2.95, 4.20, and 4.66 pp over vanilla OPD, respectively.
Moreover, \name{} reduces estimated compute cost (GFLOPs) by approximately 2.0$\times$, 7.6$\times$, and 2.7$\times$ compared with SPOT \cite{spot}, GC-OPD \cite{gcopd}, and OPDVR \cite{opdvr}, respectively by correcting only $\sim$0.004\% of tokens.
Ablation studies further validate the effectiveness of batch-global Q2 prefix selection and risk-constrained target correction under a small scouting budget. 
These findings demonstrate that our method at uncertain prefixes enables both effective and efficient capability-aware distillation.
Our contributions are as follows:
\begin{itemize}
    \item We conduct token-level empirical analyses showing that lower-ranked teacher candidates sometimes rescue failed Top-1 student continuations, particularly at high-entropy, low-divergence (Q2) prefixes, revealing a limitation of  on-policy distillation where the divergence signal is weak and teacher preferences become unreliable.
    
    \item We propose \name{}, which selectively scouts teacher-proposed candidates at Q2 prefixes via student continuations, constrains target corrections using student success rate confidence intervals, and applies updates through an exact sparse reverse-KL difference.
    
    \item Across six mathematical reasoning benchmarks and three student scales, \name{} achieves the highest Macro-6 Avg@8 and Pass@8 among all compared methods, while reducing estimated compute at 1.7B by 2.0--7.6$\times$ compared with outcome-corrected OPD baselines.

\end{itemize}
}

\section{Related Work}

\subsection{On-Policy Distillation and Token-Level Supervision Approach}
\dl{
Knowledge distillation transfers knowledge from a teacher model to a student by matching softened output distributions \cite{hinton2015distilling}, with its effectiveness influenced by the teacher–student capacity gap \cite{cho2019efficacy,mirzadeh2020teacherassistant}. 
Moreover, closer agreement with the teacher does not necessarily improve
student generalization \cite{stanton2021distillation, huang2022stronger}.
While sequence-level distillation relies on fixed teacher trajectories \cite{kim2016sequence}, GKD \cite{agarwal2024policy} and MiniLLM \cite{gu2024minillm} mitigate exposure bias through on-policy student rollouts and reverse-KL optimization, further extended with adaptive sampling and contrastive losses in DistiLLM and DistiLLM-2 \cite{ko2024distillm,ko2025distillm}. 
These studies motivate supervision that accounts for the states and capabilities of the student \cite{park2021studentfriendly}.

Recent work further tailors supervision to heterogeneous token-level states, as high-entropy tokens often mark critical reasoning forks \cite{wang2025beyond}. 
Accordingly, ToDi \cite{jung2025todi}, AdaKD \cite{xie2026adakd}, and TSD-KD \cite{kim2026tsdkd} adapt divergence weights, temperatures, or token selection based on local confidence. 
In on-policy distillation, EOPD \cite{jin2026entropy} incorporates forward KL at high-teacher-entropy tokens, while TIP \cite{xu2026tip} jointly analyzes student entropy and teacher--student divergence. 
However, these approaches treat the teacher distribution as a reliable target, whereas \name{} identifies preference--outcome reversals at high-entropy, low-divergence prefixes and calibrates targets via continuation outcomes.
}

\subsection{Outcome-Guided Distillation}
\dl{
Beyond trajectory-level outcome rewards used in GRPO \cite{shao2024deepseekmath}, continuation rollouts provide a way to evaluate intermediate reasoning states by estimating the probability of reaching a correct final answer \cite{wang2025beyond}.
Math-Shepherd \cite{wang2024math} uses sampled continuations to construct automated process supervision, Rewarding Progress \cite{setlur2025rewarding} measures changes in future success probability across reasoning steps, and VinePPO \cite{kazemnejad2024vineppo} estimates intermediate-state values for credit assignment.

To address unreliable teacher priors in distillation \cite{cho2019efficacy,li2026rethinking}, Uni-OPD \cite{hou2026uni}, OPDVR \cite{opdvr}, and GC-OPD \cite{gcopd} incorporate trajectory-level outcomes to modulate teacher feedback, whereas R$^2$-OPD \cite{r2opd} filters span-level supervision by reasoning progress. SPOT \cite{spot} probes verifier-scored student continuations to construct teacher-anchored local targets. 
Yet, broad outcome calibration incurs heavy rollout costs \cite{opdvr,gcopd}, while directly trusting empirical success rates from few continuations is susceptible to finite-sample variance \cite{spot}.Moreover, it remains unclear which tokens are worth correcting for more efficient learning. 
Guided by the two-axis state taxonomy \cite{xu2026tip}, \name{} selectively scouts batch-global high-entropy, low-divergence prefixes and bounds target shifts via confidence intervals \cite{hoeffding} to achieve SOTA performance with less compute.}
\section{Methodology}
\label{sec:method}

\begin{figure}[!h]
\centering
\includegraphics[width=\columnwidth]{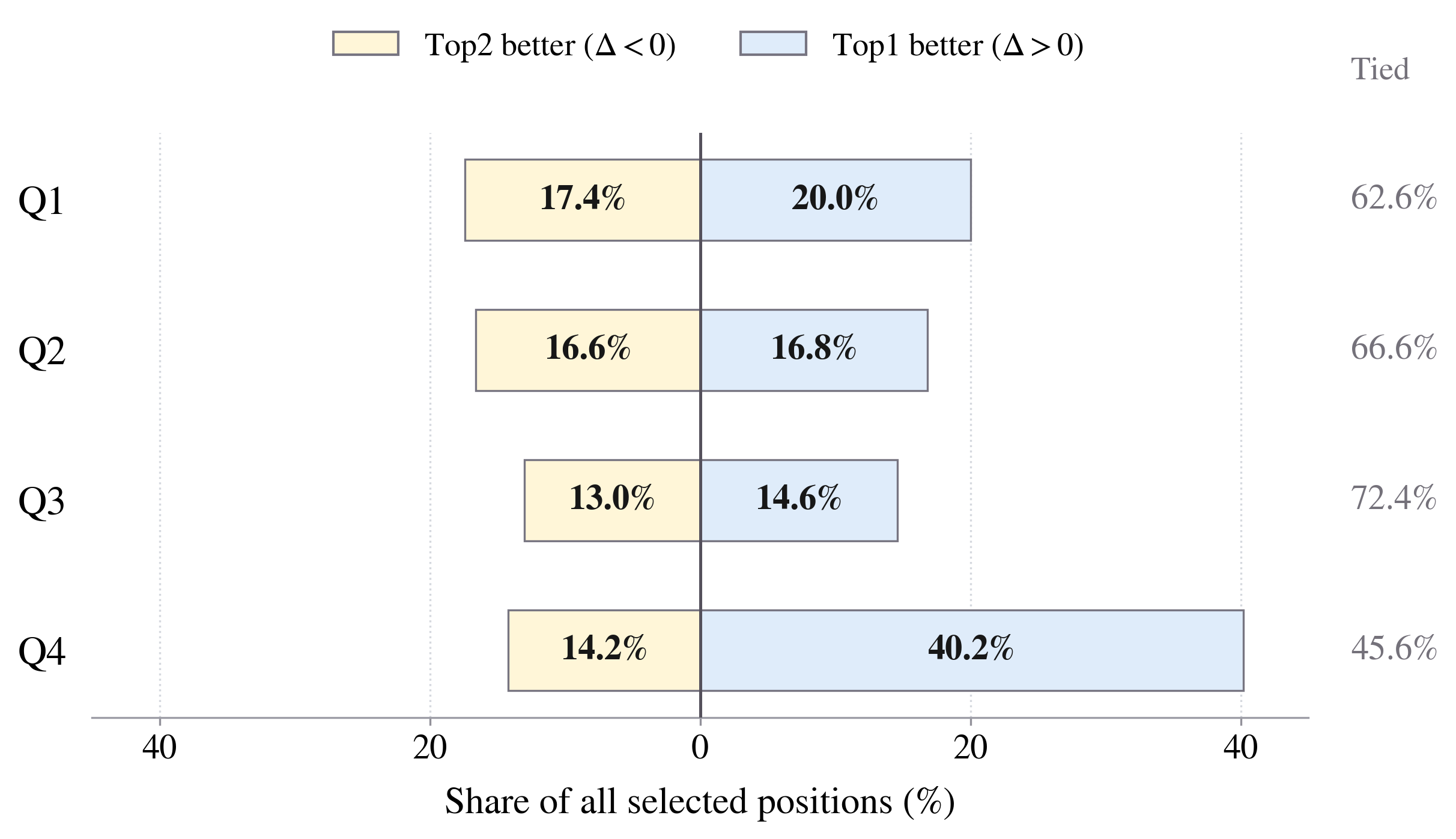}
\caption{\textbf{Teacher preference versus student continuation success.} After OPD, each Q1--Q4 directional score selects one prefix per MATH500 problem. We compare empirical success rates from 16 student continuations per teacher candidate, with $\Delta=\widehat Q_{\mathrm{Top1}}-\widehat Q_{\mathrm{Top2}}$. Percentages use all 500 selected positions per score, including ties. }
\label{fig:top1_top2_outcomes}
\end{figure}

\begin{figure*}[!t]
\centering
\includegraphics[width=\textwidth]{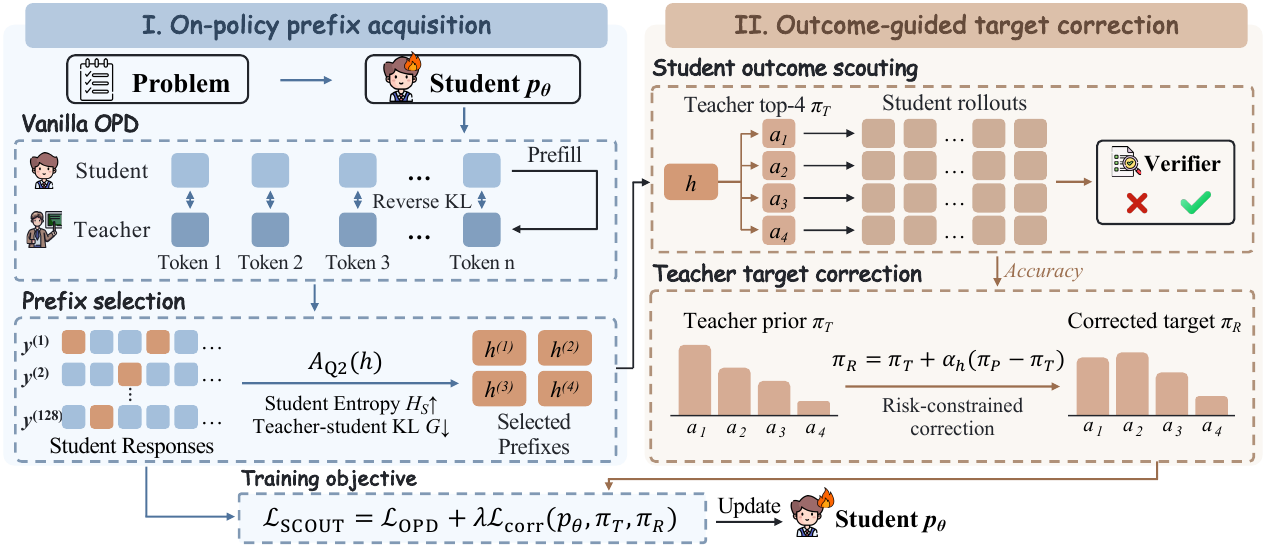}
\caption{\textbf{\scout\ overview.} \textbf{(I)} From on-policy student responses, we select prefixes with high student entropy and low student--teacher KL divergence. \textbf{(II)} At each selected prefix, we perform outcome scouting through student rollouts and tilt the teacher prior toward higher-success-rate candidates under a confidence-interval risk constraint. We update the student by combining dense on-policy distillation over all tokens with sparse reverse-KL correction at selected prefixes.}
\label{fig:method}
\end{figure*}

\subsection{Preliminaries and Empirical Analysis}
\label{sec:preliminaries}
\dl{
\noindent\textbf{Problem Formulation.}
On-policy distillation (OPD) optimizes a student policy $p_\theta$ toward a fixed teacher $T$ over vocabulary $V$ on trajectories sampled from the rollout policy $S = p_{\theta_{\mathrm{old}}}$. At each student-visited prefix $h_t = (x, y_{<t})$, OPD minimizes the token-level reverse KL divergence:
\begin{equation}
\ell_{\mathrm{OPD}}(h_t; \theta) = D_{\mathrm{KL}}\!\left(p_\theta(\cdot \mid h_t) \,\|\, T(\cdot \mid h_t)\right),
\label{eq:opd}
\end{equation}
aggregated over all valid response tokens. However, minimizing \autoref{eq:opd} is outcome-blind: when teacher-preferred tokens exceed the student's continuation capability, matching raw teacher probabilities reinforces failed top-1 branches while suppressing lower-ranked candidates that the student can actually solve (\autoref{fig:motivation}(a)) \cite{hou2026uni,jin2026entropy,li2026rethinking}.

To quantify this mismatch between teacher token rank and student continuation outcome, we pair a Qwen3-8B teacher with a Qwen3-1.7B-Base student on MATH500 (empirical setups in \autoref{app:empirical_details}). Along the student's original greedy trajectories, we independently branch from nine relative progress positions ($10\%$--$90\%$) by forcing the teacher Top-1 non-special token followed by greedy student continuation. On problems where this Top-1 branch fails ($257$--$267$ per position), replacing the forced token with a teacher Top-2--4 candidate rescues up to $23.6\%$ ($63/267$) of failures via at least one alternative branch (\autoref{fig:motivation}(b)), suggesting that OPD may benefit from calibrating targets with student continuation outcomes.

}

\dl{
\noindent\textbf{Mechanistic Analysis.}
However, evaluating student continuations at every token is computationally costly, requiring us to prioritize prefixes where teacher preferences become unreliable and vanilla OPD offers little signal.
Following TIP \cite{xu2026tip}, we characterize each prefix $h$ via normalized student entropy $H_S(h)$ and student--teacher KL divergence $G(h)$:
\begin{equation}
\begin{aligned}
H_S(h) &= -\frac{1}{\log |V|} \sum_{v \in V} S(v \mid h) \log S(v \mid h), \\
G(h) &= D_{\mathrm{KL}}\!\left(S(\cdot \mid h) \,\|\, T(\cdot \mid h)\right).
\end{aligned}
\label{eq:two_axis}
\end{equation}
As shown in \autoref{fig:analysis_2}, $H_S(h)$ and $G(h)$ partition prefixes into four quadrants. In Q4, both models are confident and aligned on concentrated teacher targets. In Q1 and Q3 (both high $G$), large divergence provides a strong reverse-KL signal (\autoref{eq:opd}) for distributional alignment. In contrast, Q2 (high $H_S$, low $G$) exhibits shared uncertainty: $S$ and $T$ are already close yet remain dispersed across multiple candidates, so further reverse-KL minimization provides little signal to resolve uncertain token choices.

We next evaluate a vanilla-OPD-trained Qwen3-1.7B student with the Qwen3-8B teacher on student-generated responses across all 500 MATH500 problems. Using percentile directional scores from $H_S(h)$ and $G(h)$, we select one top-scoring prefix per problem for each Q1--Q4 direction, separately force the teacher's Top-1 and Top-2 candidates, and sample 16 student continuations per candidate to compare empirical success rates ($\Delta = \widehat{Q}_{\mathrm{Top1}} - \widehat{Q}_{\mathrm{Top2}}$). As shown in \autoref{fig:top1_top2_outcomes}, teacher preference is largely reliable in Q4, where Top-1 outperforms Top-2 at $40.2\%$ of positions versus $14.2\%$, whereas Top-1's lead narrows in Q1 and Q3 and virtually vanishes in Q2 ($16.8\%$ vs.\ $16.6\%$, with $66.6\%$ tied). Thus, while Q4 needs little correction and Q1/Q3 still benefit from vanilla OPD alignment, Q2 combines low divergence with unreliable teacher preferences, making Q2 prefixes the priority target for outcome-based calibration.
}

\subsection{SCOUT-OPD}

Motivated by \autoref{sec:preliminaries}, we propose \name{} (\autoref{fig:method}), which augments vanilla OPD by calibrating teacher targets at selected Q2 prefixes with student continuation outcomes. Below, we detail its prefix selection, risk-constrained target correction, and training objective.

\noindent\textbf{Prefix Selection.}
Over all valid non-special prefixes in a training batch $\mathcal{B}$, we convert $H_S(h)$ and $G(h)$ (\autoref{eq:two_axis}) into batch-wide percentile ranks to normalize their scale differences and define the Q2 score:
\begin{equation}
A_{\mathrm{Q2}}(h) = \mathrm{pct}_{\mathcal{B}}\!\left(H_S(h)\right) - \mathrm{pct}_{\mathcal{B}}\!\left(G(h)\right).
\label{eq:q2_score}
\end{equation}
We then select the top-$M$ prefixes globally across $\mathcal{B}$, without hard quadrant thresholds or per-response quotas, to focus the scouting budget on states with peak shared uncertainty.

\begin{table*}[!t]
\centering
\caption{
\cl{
\textbf{Main results (\%) on six mathematical reasoning
benchmarks across three student scales.} Bold indicates the best performance and underline indicates the second-best. 
{\footnotesize
$^{\dagger}$Five-benchmark results are from
EOPD~\cite{jin2026entropy}; HMMT60 results are evaluated under our protocol.}}
\label{tab: Main results on six mathematical reasoning benchmarks across three student scales}}
\begingroup
\SpotTableFont
\setlength{\tabcolsep}{1.05pt}
\renewcommand{\arraystretch}{1.00}
\setlength{\aboverulesep}{1pt}
\setlength{\belowrulesep}{1pt}
\begin{tabular*}{\textwidth}{@{\extracolsep{\fill}}l rrrrrr >{\columncolor{macrotint}}r @ {\hspace{5pt}} rrrrrr >{\columncolor{macrotint}}r @{}}
\toprule
\multirow{2}{*}{\textbf{Method}} & \multicolumn{7}{c}{\textbf{Avg@8 (\%)}} & \multicolumn{7}{c}{\textbf{Pass@8 (\%)}}\\
\cmidrule(lr){2-8}\cmidrule(lr){9-15}
 & \shortstack{MATH\\500} & AMC23 & Olympiad & HMMT60 & AIME24 & AIME25 & Macro-6 & \shortstack{MATH\\500} & AMC23 & Olympiad & HMMT60 & AIME24 & AIME25 & Macro-6\\

\midrule
\multicolumn{15}{c}{\textit{Student: \textbf{Qwen3-0.6B-Base}\quad Training Data: MATH \cite{math}}}\\
\midrule
KD$^{\dagger}$~\citep{hinton2015distilling} & 47.80 & 23.43 & 18.15 & \textbf{1.25} & 2.19 & 0.83 & \cellcolor{macrotint}15.61 & 69.60 & 52.50 & 36.59 & \textbf{8.33} & 6.67 & 6.67 & \cellcolor{macrotint}30.06\\
GRPO$^{\dagger}$~\citep{shao2024deepseekmath} & 51.83 & 25.25 & 18.91 & 0.83 & \textbf{4.58} & 0.83 & \cellcolor{macrotint}17.04 & 74.40 & 55.00 & 34.96 & \underline{6.67} & \underline{10.00} & \underline{10.00} & \cellcolor{macrotint}31.84\\
\rowcolor{gray!10}
OPD$^{\dagger}$~\citep{agarwal2024policy} & 50.09 & 24.69 & \underline{20.15} & 0.63 & 2.50 & 1.25 & \cellcolor{macrotint}16.55 & 73.20 & 57.50 & 37.19 & 3.33 & \underline{10.00} & 6.67 & \cellcolor{macrotint}31.32\\
EOPD$^{\dagger}$~\citep{jin2026entropy} & \underline{52.02} & \underline{27.81} & 19.52 & 0.83 & \underline{4.17} & 1.25 & \cellcolor{macrotint}\underline{17.60} & 76.00 & 55.00 & 39.56 & 5.00 & \textbf{13.33} & 6.67 & \cellcolor{macrotint}32.59\\
SPOT~\citep{spot} & 50.78 & \textbf{29.69} & 20.09 & \underline{1.04} & 1.67 & 0.83 & \cellcolor{macrotint}17.35 & 75.80 & \underline{60.00} & \textbf{42.58} & 1.67 & \underline{10.00} & 6.67 & \cellcolor{macrotint}\underline{32.79}\\
GC-OPD~\citep{gcopd} & 50.98 & \underline{27.81} & 18.19 & 0.83 & 2.50 & 1.25 & \cellcolor{macrotint}16.93 & \underline{76.80} & \underline{60.00} & 39.17 & 3.33 & \underline{10.00} & 6.67 & \cellcolor{macrotint}32.66\\
OPDVR~\citep{opdvr} & 28.23 & 14.38 & 12.57 & 0.63 & 1.25 & \textbf{2.08} & \cellcolor{macrotint}9.86 & 69.60 & 47.50 & 35.91 & 3.33 & \underline{10.00} & \textbf{13.33} & \cellcolor{macrotint}29.95\\
\rowcolor{spotrow}
SCOUT-OPD & \textbf{52.30} & \textbf{29.69} & \textbf{21.20} & \textbf{1.25} & 3.33 & \underline{1.67} & \cellcolor{macrotint}\textbf{18.24} & \textbf{78.80} & \textbf{65.00} & \underline{41.84} & 3.33 & 6.67 & \underline{10.00} & \cellcolor{macrotint}\textbf{34.27}\\
\midrule
\multicolumn{15}{c}{\textit{Student: \textbf{Qwen3-1.7B-Base}\quad Training Data: MATH \cite{math}}}\\
\midrule
KD$^{\dagger}$~\citep{hinton2015distilling} & 63.80 & 38.11 & 27.66 & 1.88 & \underline{10.06} & 3.36 & \cellcolor{macrotint}24.15 & 84.20 & 70.00 & 48.40 & 5.00 & 20.00 & \underline{16.67} & \cellcolor{macrotint}40.71\\
GRPO$^{\dagger}$~\citep{shao2024deepseekmath} & \underline{68.83} & \underline{40.62} & 29.89 & 1.04 & 9.17 & 4.58 & \cellcolor{macrotint}25.69 & 84.60 & 70.00 & 50.81 & 6.67 & 20.00 & \underline{16.67} & \cellcolor{macrotint}41.46\\
\rowcolor{gray!10}
OPD$^{\dagger}$~\citep{agarwal2024policy} & 67.76 & 39.06 & 30.09 & 2.50 & 8.33 & 6.25 & \cellcolor{macrotint}25.67 & 84.80 & 70.00 & 51.56 & 5.00 & 20.00 & \underline{16.67} & \cellcolor{macrotint}41.34\\
EOPD$^{\dagger}$~\citep{jin2026entropy} & 68.73 & \textbf{41.88} & 30.28 & 2.50 & \textbf{10.42} & 5.83 & \cellcolor{macrotint}\underline{26.61} & \textbf{87.60} & \textbf{75.00} & 51.11 & \underline{8.33} & \underline{23.33} & \underline{16.67} & \cellcolor{macrotint}\underline{43.67}\\
SPOT~\citep{spot} & 66.98 & 36.56 & \underline{32.08} & \underline{2.71} & 9.58 & 6.25 & \cellcolor{macrotint}25.69 & \textbf{87.60} & 65.00 & 55.04 & 6.67 & 20.00 & 13.33 & \cellcolor{macrotint}41.27\\
GC-OPD~\citep{gcopd} & 68.15 & 36.25 & 32.05 & \underline{2.71} & \textbf{10.42} & 5.42 & \cellcolor{macrotint}25.83 & \underline{87.20} & 67.50 & \textbf{55.93} & 6.67 & \textbf{26.67} & 13.33 & \cellcolor{macrotint}42.88\\
OPDVR~\citep{opdvr} & 65.70 & 36.25 & 26.35 & \textbf{2.92} & 7.92 & \textbf{8.33} & \cellcolor{macrotint}24.58 & 86.40 & 67.50 & 51.19 & \underline{8.33} & 20.00 & \textbf{23.33} & \cellcolor{macrotint}42.79\\
\rowcolor{spotrow}
SCOUT-OPD & \textbf{69.05} & \textbf{41.88} & \textbf{33.53} & \textbf{2.92} & 9.58 & \underline{7.50} & \cellcolor{macrotint}\textbf{27.41} & \underline{87.20} & \underline{72.50} & \underline{55.19} & \textbf{11.67} & \underline{23.33} & \textbf{23.33} & \cellcolor{macrotint}\textbf{45.54}\\
\midrule
\multicolumn{15}{c}{\textit{Student: \textbf{Qwen3-4B-Base}\quad Training Data: DAPO-Math-14k \cite{yu2026dapo}}}\\
\midrule
KD$^{\dagger}$~\citep{hinton2015distilling} & 74.73 & 48.13 & 37.33 & 5.00 & 12.50 & 12.08 & \cellcolor{macrotint}31.63 & 92.20 & 85.00 & 62.52 & 16.67 & 30.00 & 23.33 & \cellcolor{macrotint}51.62\\
GRPO$^{\dagger}$~\citep{shao2024deepseekmath} & 80.47 & \underline{58.44} & 43.37 & 3.54 & 14.85 & 12.66 & \cellcolor{macrotint}35.56 & 91.00 & 75.00 & 60.74 & 8.33 & 30.00 & 26.67 & \cellcolor{macrotint}48.62\\
\rowcolor{gray!10}
OPD$^{\dagger}$~\citep{agarwal2024policy} & 78.81 & 57.33 & 42.10 & 6.25 & \textbf{18.33} & 12.08 & \cellcolor{macrotint}35.82 & 90.80 & 80.00 & 58.80 & 16.67 & 26.67 & 30.00 & \cellcolor{macrotint}50.49\\
EOPD$^{\dagger}$~\citep{jin2026entropy} & 80.20 & \textbf{60.94} & 43.24 & 6.46 & \underline{17.92} & \underline{17.50} & \cellcolor{macrotint}\underline{37.71} & 93.00 & \underline{87.50} & 63.11 & 15.00 & \textbf{36.67} & 33.33 & \cellcolor{macrotint}\underline{54.77}\\
SPOT~\citep{spot} & 78.95 & 57.50 & \underline{46.49} & 6.04 & 16.67 & 12.08 & \cellcolor{macrotint}36.29 & \underline{93.80} & 82.50 & 67.06 & \underline{18.33} & 30.00 & 30.00 & \cellcolor{macrotint}53.62\\
GC-OPD~\citep{gcopd} & \textbf{81.30} & 57.19 & 45.60 & 5.83 & 15.42 & 15.00 & \cellcolor{macrotint}36.72 & 93.20 & \textbf{90.00} & \textbf{68.25} & 11.67 & 30.00 & 30.00 & \cellcolor{macrotint}53.85\\
OPDVR~\citep{opdvr} & 79.13 & 53.75 & 38.50 & \textbf{7.08} & 16.67 & 17.08 & \cellcolor{macrotint}35.37 & 92.20 & 85.00 & 63.65 & \textbf{20.00} & 30.00 & \underline{36.67} & \cellcolor{macrotint}54.59\\
\rowcolor{spotrow}
SCOUT-OPD & \underline{81.15} & 56.56 & \textbf{47.68} & \underline{6.88} & 15.83 & \textbf{19.58} & \cellcolor{macrotint}\textbf{37.95} & \textbf{94.60} & 80.00 & \underline{67.95} & 15.00 & \underline{33.33} & \textbf{40.00} & \cellcolor{macrotint}\textbf{55.15}\\
\bottomrule
\end{tabular*}
\endgroup
\end{table*}

\noindent\textbf{Outcome-guided Target Correction.}
At each selected prefix $h$, we take the teacher's top-$K$ valid non-special candidates $\mathcal{A}_h = \{a_1, \dots, a_K\}$, with total probability mass $\mu_h = \sum_{i=1}^K T(a_i \mid h)$ and normalized within-candidate prior $\pi_{T,i} = T(a_i \mid h) / \mu_h$. 
For outcome scouting, we append each candidate $a_i$ to $h$ and sample $n_i$ independent continuations from the frozen rollout policy $S$, computing the empirical success rate $\widehat{Q}_i=s_i/n_i$ from $s_i$ verifier-accepted answers to estimate the true continuation success probability $Q_i\in[0,1]$.
We then exponentially reweight $\pi_T$ to form the target proposal $\pi_P$ and zero-sum shift $d$:
\begin{equation}
\pi_{P,i} = \frac{\pi_{T,i} \exp(\beta \widehat{Q}_i)}{\sum_{j=1}^K \pi_{T,j} \exp(\beta \widehat{Q}_j)}, \quad d = \pi_P - \pi_T,
\label{eq:tilt}
\end{equation}
where $\beta \ge 0$ controls outcome sensitivity, tilting probability mass toward higher-performing candidates while recovering $\pi_T$ ($d = 0$) when all $\widehat{Q}_i$ tie.

Next, we construct simultaneous $(1-\delta)$ Hoeffding intervals \cite{hoeffding} $L_i = \max(0, \widehat{Q}_i - \rho_i)$ and $U_i = \min(1, \widehat{Q}_i + \rho_i)$ with radius $\rho_i = \sqrt{\log(2K/\delta) / (2n_i)}$, and compute the worst-case within-candidate utility change:
\begin{equation}
g_h(d) = \sum_{i:\, d_i \ge 0} d_i L_i + \sum_{i:\, d_i < 0} d_i U_i,
\label{eq:worst_case}
\end{equation}
crediting probability increases at $L_i$ and charging decreases at $U_i$. Given a local risk budget $\epsilon \ge 0$, we scale $d$ by the largest factor $\alpha_h \in [0, 1]$ satisfying $\alpha_h g_h(d) \ge -\epsilon$ to suppress noisy shifts under small $n_i$:
\begin{equation}
\begin{aligned}
\alpha_h &= \begin{cases}
1, & g_h(d) \ge -\epsilon, \\
-\epsilon / g_h(d), & g_h(d) < -\epsilon,
\end{cases} \\
\pi_R &= \pi_T + \alpha_h d.
\end{aligned}
\label{eq:retention}
\end{equation}
This ensures with probability at least $1-\delta$ that expected continuation success at $h$ decreases by at most $\mu_h \epsilon$, contracting $\pi_R$ toward $\pi_T$ when intervals widen.

\noindent\textbf{Training Objective.}
We map $\pi_R$ back to a full-vocabulary target $\widetilde{T}(\cdot \mid h)$ by setting $\widetilde{T}(a_i \mid h) = \mu_h \pi_{R,i}$ for $a_i \in \mathcal{A}_h$ and $\widetilde{T}(v \mid h) = T(v \mid h)$ for $v \notin \mathcal{A}_h$, preserving total candidate mass $\mu_h$. Subtracting the original reverse KL (\autoref{eq:opd}) cancels student entropy and all non-candidate terms, yielding an exact $K$-term difference at $h$:
\begin{equation}
\begin{aligned}
\Delta\ell(h; \theta) &= D_{\mathrm{KL}}(p_\theta \,\|\, \widetilde{T}) - D_{\mathrm{KL}}(p_\theta \,\|\, T) \\
&= \sum_{i=1}^K p_\theta(a_i \mid h) \log \frac{\pi_{T,i}}{\pi_{R,i}}.
\end{aligned}
\label{eq:kl_diff}
\end{equation}
Combining vanilla OPD over all valid response tokens ($m_j = 1$) with this sparse correction at selected prefixes ($b_j = 1$) across the batch gives the training objective:
\begin{equation}
\begin{aligned}
\mathcal{L}_{\mathrm{SCOUT}}(\theta) &= \mathcal{L}_{\mathrm{OPD}}(\theta) + \lambda \mathcal{L}_{\mathrm{corr}}(\theta) \\
&= \frac{1}{Z} \sum_{j} m_j \Big[ \ell_{\mathrm{OPD}}(h_j; \theta) + \lambda b_j \Delta\ell(h_j; \theta) \Big],
\end{aligned}
\label{eq:total_loss}
\end{equation}
where $Z = \sum_j m_j$ and $\lambda \ge 0$ weight the correction term. 
Continuations generated during scouting are used only to construct detached targets $\pi_R$ without backpropagation, while $p_\theta(\cdot \mid h_j)$ remains normalized over $V$; when $\pi_R = \pi_T$, $\Delta\ell(h_j; \theta)$ and its gradient vanish identically, recovering vanilla OPD without distorting candidate mass (proofs and derivations in \autoref{app:proofs}).

\section{Experiments}

\begin{table*}[!t]
\centering
\caption{
\cl{
\textbf{Prefix selection at 1.7B (\%).} B4 selects four prefixes globally per batch, and R4 selects four prefixes per response, with $K=4$, $n=4$, and risk-constrained correction fixed. Bold indicates the best performance and underline indicates the second-best.
{
\footnotesize
$^{\dagger}$OPD accuracy results are from
\autoref{tab: Main results on six mathematical reasoning benchmarks across three student scales}.
}
}
}
\label{tab: Prefix selection batch-versus-rollout allocation at 1.7B}
\begingroup
\SpotTableFont
\setlength{\tabcolsep}{1.05pt}
\renewcommand{\arraystretch}{1.00}
\setlength{\aboverulesep}{1pt}
\setlength{\belowrulesep}{1pt}
\begin{tabular*}{\textwidth}{@{\extracolsep{\fill}}ll rrrrrr >{\columncolor{macrotint}}r @ {\hspace{5pt}} rrrrrr >{\columncolor{macrotint}}r @{}}
\toprule
\multirow{2}{*}{\textbf{Selector}} & \multirow{2}{*}{\textbf{Level}} & \multicolumn{7}{c}{\textbf{Avg@8 (\%)}} & \multicolumn{7}{c}{\textbf{Pass@8 (\%)}}\\
\cmidrule(lr){3-9}\cmidrule(lr){10-16}
 & & \shortstack{MATH\\500} & AMC23 & Olympiad & HMMT60 & AIME24 & AIME25 & Macro-6 & \shortstack{MATH\\500} & AMC23 & Olympiad & HMMT60 & AIME24 & AIME25 & Macro-6\\
\midrule
\rowcolor{gray!10}
OPD$^{\dagger}$ & --- & 67.76 & 39.06 & 30.09 & 2.50 & 8.33 & 6.25 & \cellcolor{macrotint}25.67 & 84.80 & \underline{70.00} & 51.56 & 5.00 & 20.00 & 16.67 & \cellcolor{macrotint}41.34\\
\midrule
Q1 & Batch (B4) & \textbf{69.30} & 40.62 & 33.40 & \underline{2.71} & \underline{10.00} & 6.67 & \cellcolor{macrotint}\underline{27.12} & 87.60 & \textbf{72.50} & 54.90 & \textbf{11.67} & 20.00 & 20.00 & \cellcolor{macrotint}\underline{44.44}\\
\rowcolor{spotrow}
Q2 (ours) & Batch (B4) & 69.05 & \underline{41.88} & 33.53 & \textbf{2.92} & 9.58 & \underline{7.50} & \cellcolor{macrotint}\textbf{27.41} & 87.20 & \textbf{72.50} & 55.19 & \textbf{11.67} & \underline{23.33} & \underline{23.33} & \cellcolor{macrotint}\textbf{45.54}\\
Q3 & Batch (B4) & 68.83 & 37.19 & \textbf{33.74} & 1.67 & \underline{10.00} & 6.25 & \cellcolor{macrotint}26.28 & 87.00 & 65.00 & \underline{55.93} & 5.00 & 20.00 & 20.00 & \cellcolor{macrotint}42.16\\
Q4 & Batch (B4) & 68.60 & \textbf{42.81} & 32.88 & 2.29 & 7.92 & 3.33 & \cellcolor{macrotint}26.31 & 88.00 & \textbf{72.50} & 55.64 & 3.33 & 20.00 & 16.67 & \cellcolor{macrotint}42.69\\
Random & Batch (B4) & 68.42 & 36.88 & \underline{33.57} & \underline{2.71} & \underline{10.00} & 6.67 & \cellcolor{macrotint}26.37 & 85.80 & 67.50 & \textbf{56.97} & \underline{8.33} & 20.00 & 20.00 & \cellcolor{macrotint}43.10\\
\midrule
Q1 & Resp.\ (R4) & \underline{69.17} & 38.75 & 33.20 & \underline{2.71} & 9.58 & 6.25 & \cellcolor{macrotint}26.61 & \underline{88.80} & \underline{70.00} & 54.75 & 6.67 & 20.00 & 20.00 & \cellcolor{macrotint}43.37\\
Q2 & Resp.\ (R4) & 68.50 & 40.62 & 33.09 & \underline{2.71} & 9.17 & 5.42 & \cellcolor{macrotint}26.58 & 87.00 & \textbf{72.50} & 55.49 & 5.00 & 20.00 & \textbf{26.67} & \cellcolor{macrotint}\underline{44.44}\\
Q3 & Resp.\ (R4) & 68.47 & 36.25 & 33.51 & \textbf{2.92} & \textbf{10.42} & \textbf{7.92} & \cellcolor{macrotint}26.58 & \textbf{89.20} & 60.00 & 55.79 & 6.67 & \textbf{26.67} & 16.67 & \cellcolor{macrotint}42.50\\
Q4 & Resp.\ (R4) & 67.45 & 37.81 & 33.29 & 2.29 & 8.75 & \textbf{7.92} & \cellcolor{macrotint}26.25 & 88.00 & 65.00 & 55.19 & \underline{8.33} & \underline{23.33} & 16.67 & \cellcolor{macrotint}42.75\\
Random & Resp.\ (R4) & 67.92 & 40.00 & 32.27 & 1.88 & 8.75 & 5.83 & \cellcolor{macrotint}26.11 & 86.80 & \underline{70.00} & 54.75 & \underline{8.33} & \underline{23.33} & 16.67 & \cellcolor{macrotint}43.31\\
\bottomrule
\end{tabular*}
\endgroup
\end{table*}

\label{sec:experiments}
\cl{
We detail experimental setup (\autoref{sec:ex_setup}), evaluate \name{} on six mathematical reasoning benchmarks across three student scales (\autoref{sec:main_result}), analyze training efficiency (\autoref{sec:efficiency}), ablate design choices (\autoref{sec:component_ablation}), evaluate visual reasoning (\autoref{sec:visual_reasoning}) and present a case study of outcome-guided target correction (\autoref{sec:case}).
}

\subsection{Experimental Setting}
\label{sec:ex_setup}
\cl{
\noindent\textbf{Models and Training Data.}
Using Qwen3-8B as the fixed teacher, we train Qwen3-Base students \cite{yang2025qwen3} at the 0.6B and 1.7B scales on MATH \cite{math} and at the 4B scale on DAPO-Math-14k \cite{yu2026dapo}.

\noindent\textbf{Baselines.}
We compare \name{} with two groups of baselines: (1) distillation baselines without outcome verification, including off-policy KD \cite{hinton2015distilling}, vanilla OPD \cite{agarwal2024policy}, and entropy-aware EOPD \cite{jin2026entropy}; and (2) outcome-based baselines, including outcome-reward RL via GRPO \cite{shao2024deepseekmath} and three outcome-corrected OPD methods---SPOT \cite{spot}, GC-OPD \cite{gcopd}, and OPDVR \cite{opdvr}.

\noindent\textbf{Benchmarks and Metrics.}
We evaluate \name{} on six mathematical reasoning benchmarks: MATH500 \cite{math}, AMC23 \cite{maa2023amc}, OlympiadBench \cite{olympiadbench}, HMMT60 \cite{hmmt2024feb,hmmt2025feb}, AIME24 \cite{maa2024aime}, and AIME25 \cite{maa2025aime}.
We sample eight responses per problem and report mean response accuracy (Avg@8), the fraction of problems solved at least once (Pass@8), and their unweighted averages across benchmarks (Macro-6).

\noindent\textbf{Implementation Details.}
For our method, we select four prefixes per 128-problem batch and sample four student continuations per top-four teacher candidate at each prefix.
We set $\beta=2$, $\delta=0.1$, $\epsilon=0.05$, and $\lambda=1$.
Training runs for three epochs on four High-performance GPUs, with all ablations conducted using the 1.7B student.
Full experimental, cost, and ablation settings, along with dataset preprocessing and prompt templates, are provided in \autoref{app:protocol}--\autoref{app:E_prompts}.
}

\subsection{Main Results}
\label{sec:main_result}
\cl{
\autoref{tab: Main results on six mathematical reasoning benchmarks across three student scales} reports main results across all three student scales. Over vanilla OPD, \name{} improves Macro-6 Avg@8 by 1.69, 1.74, and 2.13 pp and Pass@8 by 2.95, 4.20, and 4.66 pp at 0.6B, 1.7B, and 4B, respectively. Across all compared methods, \name{} achieves the highest Macro-6 Avg@8 (18.24\%, 27.41\%, and 37.95\%) and the highest Macro-6 Pass@8 (34.27\%, 45.54\%, and 55.15\%) at every scale.

At the 1.7B scale, \name{} outperforms the second-best method EOPD by 0.80 pp in Macro-6 Avg@8 and 1.87 pp in Pass@8, and surpasses the outcome-corrected OPD baselines (SPOT, GC-OPD, and OPDVR) by 1.58--2.83 pp in Avg@8 and 2.66--4.27 pp in Pass@8, with repeated 1.7B runs and detailed per-benchmark ablations included in \autoref{app:F_additional_results}. At the 4B scale, \name{} also achieves the highest Macro-6 Avg@8 and Pass@8 across all baselines, outperforming the second-best method EOPD (37.71\% Avg@8, 54.77\% Pass@8) by 0.24 pp and 0.38 pp, and surpassing the outcome-corrected OPD baselines (SPOT, GC-OPD, and OPDVR) by 1.23--2.58 pp in Avg@8 and 0.56--1.53 pp in Pass@8 (55.15\% vs.\ 53.62\%, 53.85\%, and 54.59\%).
}

\noindent\textbf{Robustness Across Random Seeds.}
To assess robustness across random seeds, we run three independent 1.7B trainings. \name{} achieves $27.17 \pm 0.22\%$ Macro-6 Avg@8 and $45.72 \pm 0.72\%$ Pass@8, showing low run-to-run variance.
\begin{figure*}[!t]
\centering
\includegraphics[width=\linewidth]{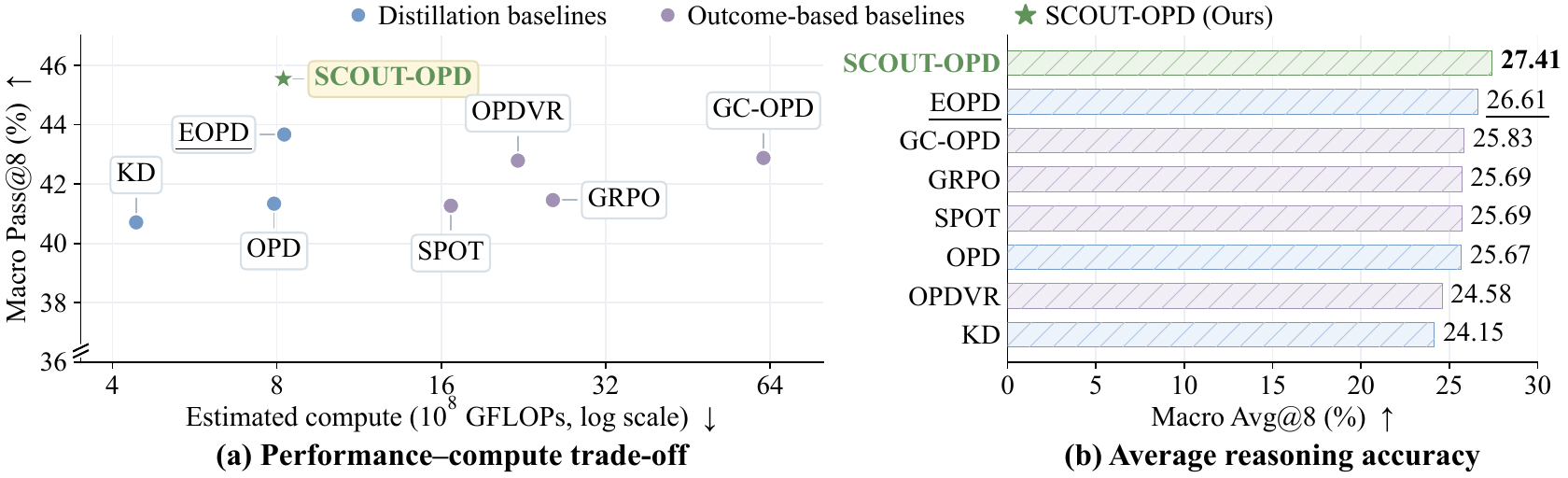}
\caption{
\cl{
\textbf{Reasoning performance and computational cost at 1.7B.}
(a) Macro Pass@8 vs.\ training compute ($10^{8}$ GFLOPs; log scale). 
(b) Macro Avg@8 for the same methods.
\name{} achieves higher accuracy with less compute than the compared outcome-corrected OPD baselines.
Detailed per-benchmark results are reported in \autoref{tab: Main results on six mathematical reasoning benchmarks across three student scales}.
}
}
\label{fig:performance_cost_1p7}
\end{figure*}

\subsection{Efficiency Analysis}
\label{sec:efficiency}
\cl{
We compare Macro-6 accuracy and training cost across all methods on the 1.7B student. As shown in \autoref{fig:performance_cost_1p7}, \name{} achieves the highest Pass@8 and Avg@8 at $8.22 \times 10^8$ GFLOPs, reducing estimated compute by $2.0\times$, $2.7\times$, and $7.6\times$ relative to SPOT, OPDVR, and GC-OPD, respectively, while also using substantially less compute than GRPO. Among outcome-free distillation baselines, off-policy KD uses the least compute by avoiding on-policy rollouts but yields much lower accuracy, whereas \name{} stays close to the single-trajectory cost of OPD and EOPD, adding only 3.9\% estimated compute over vanilla OPD.

The efficiency of \name{} stems from three design choices across generation, scoring, and optimization. First, \name{} retains single-trajectory on-policy generation: batch-global Q2 selection reuses OPD statistics and adds at most 64 partial continuations per batch, avoiding the per-problem multi-rollout or dense branching sampling of prior outcome-guided methods. Second, rule-based outcome verification grades continuations without querying the teacher, eliminating extra teacher forward passes over auxiliary rollouts. Third, sparse target correction applies detached updates only at selected prefixes, preserving a single-sequence backward pass without backpropagating over multiple rollouts per problem.
}

\subsection{Ablation Studies}
\label{sec:component_ablation}

\noindent\textbf{Prefix Selection.}
\cl{
We compare our Q2 selector with uniform random selection and three alternative batch-percentile directional scores for Q1, Q3, and Q4. We evaluate each selector under two allocation scopes: selecting four prefixes globally per batch (B4) versus four prefixes per response (R4). As shown in \autoref{tab: Prefix selection batch-versus-rollout allocation at 1.7B}, Q2 under B4 achieves the highest Macro-6 Avg@8 (27.41\%) and Pass@8 (45.54\%), outperforming Random by 1.04 and 2.44 pp, Q1 by 0.29 and 1.10 pp, and Q3/Q4 by at least 1.10 and 2.85 pp. Under R4, Q2 still achieves the highest Pass@8 (44.44\%), yet drops 0.83 pp in Avg@8 and 1.10 pp in Pass@8 below its B4 result despite evaluating far more positions per update. 
This indicates that concentrating outcome evaluation on the top-scoring Q2 prefixes across the batch is more effective than selecting prefixes from every response.
}

\noindent\textbf{Target Correction.}
\cl{
Fixing Q2/B4 selection, we compare four rules for setting the retention factor $\alpha_h$ in $\pi_R = \pi_T + \alpha_h d$: Point applies the full shift ($\alpha_h = 1$), Fixed uses a constant factor $\alpha_h = \alpha_F$, TV-only caps total-variation distance via $\operatorname{TV}(\pi_R, \pi_T) \le \epsilon$, and Risk adapts $\alpha_h$ using candidate-level Hoeffding intervals $[L_i, U_i]$. As shown in \autoref{tab: Target correction}, Risk achieves the highest Macro-6 Avg@8 (27.41\%) and Pass@8 (45.54\%) at comparable compute ($8.22 \times 10^8$ GFLOPs). Specifically, Risk improves Avg@8 and Pass@8 over Point by 1.15 and 2.28 pp, over Fixed by 1.22 and 1.94 pp, and over TV-only by 0.52 and 0.68 pp.
Bounding target shifts mitigates finite-sample variance, and candidate-specific intervals provide finer risk control than a uniform distance cap.
}

\begin{table}[!htbp]
\centering\footnotesize
\caption{\textbf{Target correction at 1.7B.} All variants use Q2 prefix selection ($M=4$, $K=4$, $n=4$). We report Macro-6 accuracy (\%), training time (GPUh), and estimated compute ($10^8$ GFLOPs).
{
\footnotesize
$^{\dagger}$OPD accuracy is taken from \autoref{tab: Main results on six mathematical reasoning benchmarks across three student scales}.}
}
\label{tab: Target correction}
\setlength{\tabcolsep}{3pt}
\renewcommand{\arraystretch}{0.95}
\setlength{\aboverulesep}{1pt}
\setlength{\belowrulesep}{1pt}
\begin{tabular*}{\columnwidth}{@{\extracolsep{\fill}}lrrrr@{}}
\toprule
Correction & Avg@8$\uparrow$ & Pass@8$\uparrow$ & GPUh$\downarrow$ & $10^8$ GFLOPs$\downarrow$\\
\midrule
\rowcolor{gray!10}
OPD$^{\dagger}$ & 25.67 & 41.34 & \textbf{12.54} & \textbf{7.91}\\
\midrule
Point est.\ ($\alpha_h = 1$) & 26.26 & 43.26 & 13.65 & 8.34\\
Fixed scale ($\alpha_h = \alpha_F$) & 26.19 & 43.60 & 13.73 & 8.29\\
TV-only ($\mathrm{TV} \le \epsilon$) & \underline{26.89} & \underline{44.86} & 14.29 & 8.32\\
Risk-constrained (ours) & \textbf{27.41} & \textbf{45.54} & \underline{13.38} & \underline{8.22}\\
\bottomrule
\end{tabular*}
\end{table}

\noindent\textbf{Scouting Budget.}
\cl{
We vary the number of batch-global selected prefixes $M \in \{1, 2, 4, 8, 16\}$ while fixing Q2 selection, Risk correction, $K=4$ candidates, and $n=4$ continuations per candidate. 
As shown in \autoref{tab: Scout budget}, correcting even a single prefix per batch ($M=1$) increases Macro-6 Avg@8 from 25.67\% to 26.83\% (+1.16 pp) and Pass@8 from 41.34\% to 44.82\% (+3.48 pp) with minimal extra compute ($8.05$ vs.\ $7.91 \times 10^8$ GFLOPs). Accuracy is highest at $M=4$ (27.41\% Avg@8 and 45.54\% Pass@8), whereas increasing $M$ to $8$ or $16$ raises compute to $8.68\text{--}9.58 \times 10^8$ GFLOPs while reducing Avg@8 to $26.33\%\text{--}26.55\%$ and Pass@8 to $44.38\%\text{--}44.48\%$. 
Correcting a few top-ranked Q2 prefixes per batch captures the primary gains, while larger budgets include lower-scoring positions that benefit less from outcome calibration.
}

\begin{table}[!htbp]
\centering\footnotesize
\caption{\textbf{Scouting budget at 1.7B.} Varying selected prefixes per batch $M$ under Q2 selection and risk-constrained correction ($K=4$, $n=4$). We report Macro-6 accuracy (\%), training time (GPUh), and estimated compute ($10^8$ GFLOPs).
{
\footnotesize
$^{\dagger}$OPD accuracy is taken from
\autoref{tab: Main results on six mathematical reasoning benchmarks across three student scales}.
}
}
\label{tab: Scout budget}
\setlength{\tabcolsep}{3pt}
\renewcommand{\arraystretch}{0.95}
\setlength{\aboverulesep}{1pt}
\setlength{\belowrulesep}{1pt}
\begin{tabular*}{\columnwidth}{@{\extracolsep{\fill}}lrrrr@{}}
\toprule
Prefixes / batch ($M$) & Avg@8$\uparrow$ & Pass@8$\uparrow$ & GPUh$\downarrow$ & $10^8$ GFLOPs$\downarrow$\\
\midrule
\rowcolor{gray!10}
OPD$^{\dagger}$ ($M = 0$) & 25.67 & 41.34 & \textbf{12.54} & \textbf{7.91}\\
\midrule
1 & 26.83 & \underline{44.82} & 12.67 & \underline{8.05}\\
2 & \underline{26.95} & 43.34 & \underline{12.62} & 8.06\\
4 (ours) & \textbf{27.41} & \textbf{45.54} & 13.38 & 8.22\\
8 & 26.33 & 44.38 & 14.58 & 8.68\\
16 & 26.55 & 44.48 & 16.05 & 9.58\\
\bottomrule
\end{tabular*}
\end{table}

\noindent\textbf{Continuation Count.}
\cl{
Finally, we vary the number of student continuations per candidate $n \in \{2, 4, 8, 16, 32\}$ under the default $M=4$, $K=4$ setting. As shown in \autoref{tab: Continuation-count sensitivity at 1.7B summary}, increasing $n$ from $2$ to $4$ improves Macro-6 Avg@8 by 0.62 pp (26.79\% to 27.41\%) and Pass@8 by 1.12 pp (44.42\% to 45.54\%) while adding only $0.15 \times 10^8$ GFLOPs ($8.07$ to $8.22 \times 10^8$). Larger continuation counts ($n \in \{8, 16, 32\}$) require $8.63\text{--}10.63 \times 10^8$ GFLOPs without consistent gains: $n=16$ reaches 27.45\% Avg@8 (+0.04 pp over $n=4$) but lowers Pass@8 by 1.01 pp (44.53\%), and $n=32$ yields lower Avg@8 (26.24\%) and Pass@8 (45.02\%). Because confidence-interval risk control shrinks noisy shifts at small $n$, four continuations per candidate already provide effective outcome supervision without deeper rollouts.

}

\begin{table}[t]
\centering\footnotesize
\caption{\textbf{Continuation count at 1.7B.} We vary student continuations per candidate $n$ under Q2 selection and risk-constrained correction ($M=4$, $K=4$). We report Macro-6 accuracy (\%), training time (GPUh), and estimated compute ($10^8$ GFLOPs).
{
\footnotesize
$^{\dagger}$OPD accuracy is taken from
\autoref{tab: Main results on six mathematical reasoning benchmarks across three student scales}.
}
}
\label{tab: Continuation-count sensitivity at 1.7B summary}
\setlength{\tabcolsep}{3pt}
\renewcommand{\arraystretch}{0.95}
\setlength{\aboverulesep}{1pt}
\setlength{\belowrulesep}{1pt}
\begin{tabular*}{\columnwidth}{@{\extracolsep{\fill}}lrrrr@{}}
\toprule
Continuations ($n$) & Avg@8$\uparrow$ & Pass@8$\uparrow$ & GPUh$\downarrow$ & $10^8$ GFLOPs$\downarrow$\\
\midrule
\rowcolor{gray!10}
OPD$^{\dagger}$ & 25.67 & 41.34 & \textbf{12.54} & \textbf{7.91}\\
\midrule
2 & 26.79 & 44.42 & \underline{12.71} & \underline{8.07}\\
\rowcolor{spotrow}
4 (ours) & \underline{27.41} & \textbf{45.54} & 13.38 & 8.22\\
8 & 27.07 & 44.03 & 13.57 & 8.63\\
16 & \textbf{27.45} & 44.53 & 15.78 & 9.31\\
32 & 26.24 & \underline{45.02} & 15.50 & 10.63\\
\bottomrule
\end{tabular*}
\end{table}

\begin{figure}[!t]
    \centering
    \includegraphics[width=\linewidth]{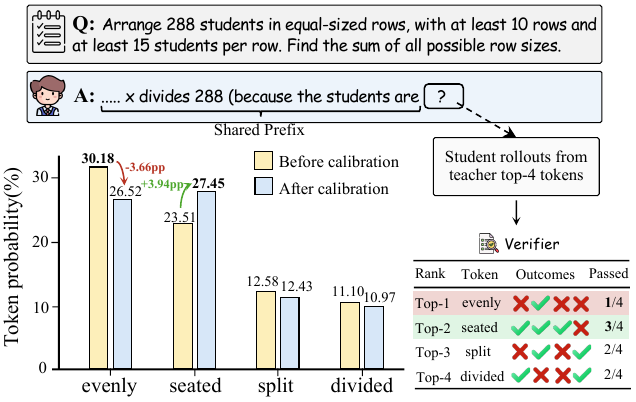}
    \caption{\textbf{Case study.}
    \cl{
    At the same prefix, student continuations succeed in three of four
    rollouts after ``seated'', compared with one of four after
    the teacher-preferred ``evenly''.
    Using these outcomes, \name{} shifts target probability toward
    ``seated'', reversing the teacher's ordering of the two candidates.}
    }
    \label{fig:s051_cases}
\end{figure}
\subsection{Visual Reasoning}
\label{sec:visual_reasoning}

We compare \name{} with vanilla OPD in a visual reasoning setting, using InternVL3.5-2B-Instruct as the student and InternVL3.5-8B as the teacher \cite{wang2025internvl3}. 
Both methods are trained on Geometry3K \cite{lu2021inter} for 65 steps with a batch size of 32, a learning rate of $10^{-6}$, and one main rollout per prompt ($n=1$).
\autoref{tab:visual_reasoning} reports single-sample accuracy on three visual reasoning benchmarks---MathVista \cite{lu2024mathvista}, MathVerse \cite{zhang2024mathverse}, and DynaMath \cite{zou2025dynamath}---under identical inference settings and the same local GPT-OSS-120B judge \cite{agarwal2025gpt}.

\begin{table}[!htbp]
\centering\footnotesize
\caption{\textbf{Visual reasoning with a 2B student.}
Accuracy (\%) on three selected benchmarks.
Gain denotes the improvement over vanilla OPD in
percentage points.}
\label{tab:visual_reasoning}
\begingroup
\setlength{\tabcolsep}{3pt}
\renewcommand{\arraystretch}{0.95}
\setlength{\aboverulesep}{1pt}
\setlength{\belowrulesep}{1pt}
\begin{tabular*}{\columnwidth}{@{\extracolsep{\fill}}lrrr@{}}
\toprule
Method
& \shortstack{MathVista\\MINI$\uparrow$}
& \shortstack{MathVerse\\Vision-only$\uparrow$}
& \shortstack{DynaMath\\Worst case$\uparrow$} \\
\midrule
\rowcolor{gray!10}
Vanilla OPD
& 58.60 & 13.45 & 5.79 \\
\rowcolor{spotrow}
\textbf{SCOUT-OPD}
& \textbf{60.00} & \textbf{13.58} & \textbf{6.39} \\
\midrule
Gain (pp)
& +1.40 & +0.13 & +0.60 \\
\bottomrule
\end{tabular*}
\endgroup
\end{table}

\subsection{Case Study}
\label{sec:case}
\cl{
\autoref{fig:s051_cases} illustrates outcome-guided target correction.
Although the teacher prefers ``evenly'', student continuations succeed
in only $1/4$ rollouts, compared with $3/4$ for ``seated''.
Under the local risk constraint, \name{} raises the target probability
of ``seated'' above that of ``evenly'' while preserving total candidate
mass. Additional case-study details are provided in \autoref{app:extended_case}.
}
\section{Conclusion}
\label{sec:conclusion}
\cl{
Our work investigates the mismatch between teacher token preferences and student continuation capability in on-policy distillation. Our token-level analyses show that lower-ranked teacher candidates sometimes rescue failed Top-1 branches, and that at high-entropy, low-divergence (Q2) prefixes, reverse-KL supervision weakens while teacher preferences become unreliable under shared uncertainty. Motivated by these findings, we propose \name{}, which selectively scouts teacher candidates at batch-global Q2 prefixes via student continuations outcomes and applies updates through an exact mass-preserving sparse reverse-KL difference. Across six mathematical reasoning benchmarks and three student scales (0.6B, 1.7B, and 4B), \name{} consistently improves both Avg@8 and Pass@8 over vanilla OPD and achieves the highest Macro-6 Avg@8 and Pass@8 among all compared methods, while reducing training cost by $2.0$--$7.6\times$ relative to outcome-corrected OPD baselines. Overall, \name{} demonstrates that selective outcome calibration effectively adapts dense teacher supervision to student capability with minimal computational overhead.
}

\FloatBarrier

{
\small
\bibliographystyle{ieeenat_fullname}
\bibliography{references}

\begin{thebibliography}{49}
\providecommand{\natexlab}[1]{#1}
\providecommand{\url}[1]{\texttt{#1}}
\expandafter\ifx\csname urlstyle\endcsname\relax
  \providecommand{\doi}[1]{doi: #1}\else
  \providecommand{\doi}{doi: \begingroup \urlstyle{rm}\Url}\fi

\bibitem[Agarwal et~al.(2024)Agarwal, Vieillard, Zhou, Stanczyk, Ramos~Garea, Geist, and Bachem]{agarwal2024policy}
Rishabh Agarwal, Nino Vieillard, Yongchao Zhou, Piotr Stanczyk, Sabela Ramos~Garea, Matthieu Geist, and Olivier Bachem.
\newblock On-policy distillation of language models: Learning from self-generated mistakes.
\newblock In \emph{International Conference on Learning Representations}, pages 21246--21263, 2024.

\bibitem[Agarwal et~al.(2025)Agarwal, Ahmad, Ai, Altman, Applebaum, Arbus, Arora, Bai, Baker, Bao, et~al.]{agarwal2025gpt}
Sandhini Agarwal, Lama Ahmad, Jason Ai, Sam Altman, Andy Applebaum, Edwin Arbus, Rahul~K Arora, Yu Bai, Bowen Baker, Haiming Bao, et~al.
\newblock gpt-oss-120b \& gpt-oss-20b model card.
\newblock \emph{arXiv preprint arXiv:2508.10925}, 2025.

\bibitem[Cho and Hariharan(2019)]{cho2019efficacy}
Jang~Hyun Cho and Bharath Hariharan.
\newblock On the efficacy of knowledge distillation.
\newblock In \emph{2019 IEEE/CVF International Conference on Computer Vision (ICCV)}, pages 4793--4801. IEEE, 2019.

\bibitem[Gu et~al.(2024)Gu, Dong, Wei, and Huang]{gu2024minillm}
Yuxian Gu, Li Dong, Furu Wei, and Minlie Huang.
\newblock Minillm: Knowledge distillation of large language models.
\newblock In \emph{International Conference on Learning Representations}, pages 32694--32717, 2024.

\bibitem[He et~al.(2024)He, Luo, Bai, Hu, Thai, Shen, Hu, Han, Huang, Zhang, Liu, Qi, Liu, and Sun]{olympiadbench}
Chaoqun He, Renjie Luo, Yuzhuo Bai, Shengding Hu, Zhen Thai, Junhao Shen, Jinyi Hu, Xu Han, Yujie Huang, Yuxiang Zhang, Jie Liu, Lei Qi, Zhiyuan Liu, and Maosong Sun.
\newblock {OlympiadBench}: A challenging benchmark for promoting {AGI} with olympiad-level bilingual multimodal scientific problems.
\newblock In \emph{Proceedings of the 62nd Annual Meeting of the Association for Computational Linguistics (Volume 1: Long Papers)}, pages 3828--3850. Association for Computational Linguistics, 2024.

\bibitem[Hendrycks et~al.(2021)Hendrycks, Burns, Kadavath, Arora, Basart, Tang, Song, and Steinhardt]{math}
Dan Hendrycks, Collin Burns, Saurav Kadavath, Akul Arora, Steven Basart, Eric Tang, Dawn Song, and Jacob Steinhardt.
\newblock Measuring mathematical problem solving with the {MATH} dataset.
\newblock In \emph{Proceedings of the Neural Information Processing Systems Track on Datasets and Benchmarks}, 2021.

\bibitem[Hinton et~al.(2015)Hinton, Vinyals, and Dean]{hinton2015distilling}
Geoffrey Hinton, Oriol Vinyals, and Jeff Dean.
\newblock Distilling the knowledge in a neural network.
\newblock \emph{arXiv preprint arXiv:1503.02531}, 2015.

\bibitem[{HMMT}(2024)]{hmmt2024feb}
{HMMT}.
\newblock {HMMT February 2024: Problems and Solutions}.
\newblock Official competition archive, 2024.

\bibitem[{HMMT}(2025)]{hmmt2025feb}
{HMMT}.
\newblock {HMMT February 2025: Problems and Solutions}.
\newblock Official competition archive, 2025.

\bibitem[Hoeffding(1963)]{hoeffding}
Wassily Hoeffding.
\newblock Probability inequalities for sums of bounded random variables.
\newblock \emph{Journal of the American Statistical Association}, 58\penalty0 (301):\penalty0 13--30, 1963.

\bibitem[Hou et~al.(2026)Hou, Peng, Wang, Ruan, Zhang, Zhou, Gao, Chen, Wang, Yang, et~al.]{hou2026uni}
Wenjin Hou, Shangpin Peng, Weinong Wang, Zheng Ruan, Yue Zhang, Zhenglin Zhou, Mingqi Gao, Yifei Chen, Kaiqi Wang, Hongming Yang, et~al.
\newblock Uni-opd: Unifying on-policy distillation with a dual-perspective recipe.
\newblock \emph{arXiv preprint arXiv:2605.03677}, 2026.

\bibitem[Huang et~al.(2022)Huang, You, Wang, Qian, and Xu]{huang2022stronger}
Tao Huang, Shan You, Fei Wang, Chen Qian, and Chang Xu.
\newblock Knowledge distillation from a stronger teacher.
\newblock In \emph{Advances in Neural Information Processing Systems}, pages 33716--33727. Curran Associates, Inc., 2022.

\bibitem[Jin et~al.(2026)Jin, Min, Yang, Wei, Zhou, Kadhe, Baracaldo, and Lee]{jin2026entropy}
Woogyeol Jin, Taywon Min, Yongjin Yang, Dennis Wei, Yi Zhou, Swanand~Ravindra Kadhe, Nathalie Baracaldo, and Kimin Lee.
\newblock Entropy-aware on-policy distillation of language models.
\newblock \emph{arXiv preprint arXiv:2603.07079}, 2026.

\bibitem[Jung et~al.(2025)Jung, Yoon, Kim, and Lee]{jung2025todi}
Seongryong Jung, Suwan Yoon, DongGeon Kim, and Hwanhee Lee.
\newblock {ToDi}: Token-wise distillation via fine-grained divergence control.
\newblock In \emph{Proceedings of the 2025 Conference on Empirical Methods in Natural Language Processing}, pages 8078--8091. Association for Computational Linguistics, 2025.

\bibitem[Kazemnejad et~al.(2024)Kazemnejad, Aghajohari, Portelance, Sordoni, Reddy, Courville, and Roux]{kazemnejad2024vineppo}
Amirhossein Kazemnejad, Milad Aghajohari, Eva Portelance, Alessandro Sordoni, Siva Reddy, Aaron Courville, and Nicolas~Le Roux.
\newblock Vineppo: Refining credit assignment in rl training of llms.
\newblock \emph{arXiv preprint arXiv:2410.01679}, 2024.

\bibitem[Kim and Baek(2026)]{kim2026tsdkd}
Minsang Kim and Seung Baek.
\newblock Explain in your own words: Improving reasoning via token-selective dual knowledge distillation.
\newblock In \emph{International Conference on Learning Representations}, pages 103174--103196, 2026.

\bibitem[Kim and Rush(2016)]{kim2016sequence}
Yoon Kim and Alexander~M Rush.
\newblock Sequence-level knowledge distillation.
\newblock In \emph{Proceedings of the 2016 conference on empirical methods in natural language processing}, pages 1317--1327, 2016.

\bibitem[Ko et~al.(2024)Ko, Kim, Chen, and Yun]{ko2024distillm}
Jongwoo Ko, Sungnyun Kim, Tianyi Chen, and Se-Young Yun.
\newblock Distillm: Towards streamlined distillation for large language models.
\newblock \emph{arXiv preprint arXiv:2402.03898}, 2024.

\bibitem[Ko et~al.(2025)Ko, Chen, Kim, Ding, Liang, Zharkov, and Yun]{ko2025distillm}
Jongwoo Ko, Tianyi Chen, Sungnyun Kim, Tianyu Ding, Luming Liang, Ilya Zharkov, and Se-Young Yun.
\newblock Distillm-2: A contrastive approach boosts the distillation of llms.
\newblock \emph{arXiv preprint arXiv:2503.07067}, 2025.

\bibitem[Li et~al.(2026)Li, Zuo, He, Zhang, Xiao, Qian, Yu, Gao, Yang, Liu, et~al.]{li2026rethinking}
Yaxuan Li, Yuxin Zuo, Bingxiang He, Jinqian Zhang, Chaojun Xiao, Cheng Qian, Tianyu Yu, Huan-ang Gao, Wenkai Yang, Zhiyuan Liu, et~al.
\newblock Rethinking on-policy distillation of large language models: Phenomenology, mechanism, and recipe.
\newblock \emph{arXiv preprint arXiv:2604.13016}, 2026.

\bibitem[Lightman et~al.(2023)Lightman, Kosaraju, Burda, Edwards, Baker, Lee, Leike, Schulman, Sutskever, and Cobbe]{lightman2023lets}
Hunter Lightman, Vineet Kosaraju, Yura Burda, Harri Edwards, Bowen Baker, Teddy Lee, Jan Leike, John Schulman, Ilya Sutskever, and Karl Cobbe.
\newblock Let's verify step by step.
\newblock \emph{arXiv preprint arXiv:2305.20050}, 2023.

\bibitem[Lin et~al.(2026)Lin, Zhao, Jiang, Rao, Li, Wang, He, and Huang]{opdvr}
Wenze Lin, Jiale Zhao, Xitai Jiang, Songde Rao, Yining Li, Shenzhi Wang, Bingxiang He, and Gao Huang.
\newblock On-policy distillation with verifiable reward.
\newblock \emph{arXiv preprint arXiv:2608.24696}, 2026.

\bibitem[Lu et~al.(2021)Lu, Gong, Jiang, Qiu, Huang, Liang, and Zhu]{lu2021inter}
Pan Lu, Ran Gong, Shibiao Jiang, Liang Qiu, Siyuan Huang, Xiaodan Liang, and Song-Chun Zhu.
\newblock Inter-gps: Interpretable geometry problem solving with formal language and symbolic reasoning.
\newblock In \emph{Proceedings of the 59th Annual Meeting of the Association for Computational Linguistics and the 11th International Joint Conference on Natural Language Processing (Volume 1: Long Papers)}, pages 6774--6786, 2021.

\bibitem[Lu et~al.(2024)Lu, Bansal, Xia, Liu, Li, Hajishirzi, Cheng, Chang, Galley, and Gao]{lu2024mathvista}
Pan Lu, Hritik Bansal, Tony Xia, Jiacheng Liu, Chunyuan Li, Hannaneh Hajishirzi, Hao Cheng, Kai-Wei Chang, Michel Galley, and Jianfeng Gao.
\newblock {MathVista}: Evaluating mathematical reasoning of foundation models in visual contexts.
\newblock In \emph{International Conference on Learning Representations}, 2024.

\bibitem[Ma et~al.(2026)Ma, Wei, Zhao, Zhang, Xiao, Li, Yang, Gao, Wang, Li, et~al.]{ma2026mopd}
Wenhan Ma, Jianyu Wei, Liang Zhao, Hailin Zhang, Bangjun Xiao, Lei Li, Qibin Yang, Bofei Gao, Yudong Wang, Rang Li, et~al.
\newblock Mopd: Multi-teacher on-policy distillation for capability integration in llm post-training.
\newblock \emph{arXiv preprint arXiv:2606.30406}, 2026.

\bibitem[{Mathematical Association of America}(2023)]{maa2023amc}
{Mathematical Association of America}.
\newblock {American Mathematics Competitions (AMC) 2023}.
\newblock Competition, 2023.

\bibitem[{Mathematical Association of America}(2024)]{maa2024aime}
{Mathematical Association of America}.
\newblock {American Invitational Mathematics Examination (AIME) 2024}.
\newblock Competition, 2024.

\bibitem[{Mathematical Association of America}(2025)]{maa2025aime}
{Mathematical Association of America}.
\newblock {American Invitational Mathematics Examination (AIME) 2025}.
\newblock Competition, 2025.

\bibitem[Mirzadeh et~al.(2020)Mirzadeh, Farajtabar, Li, Levine, Matsukawa, and Ghasemzadeh]{mirzadeh2020teacherassistant}
Seyed~Iman Mirzadeh, Mehrdad Farajtabar, Ang Li, Nir Levine, Akihiro Matsukawa, and Hassan Ghasemzadeh.
\newblock Improved knowledge distillation via teacher assistant.
\newblock In \emph{Proceedings of the AAAI Conference on Artificial Intelligence}, pages 5191--5198, 2020.

\bibitem[Park et~al.(2021)Park, Cha, Jeong, Kim, and Han]{park2021studentfriendly}
Dae~Young Park, Moon-Hyun Cha, Changwook Jeong, Daesin Kim, and Bohyung Han.
\newblock Learning student-friendly teacher networks for knowledge distillation.
\newblock In \emph{Advances in Neural Information Processing Systems}, pages 13292--13303. Curran Associates, Inc., 2021.

\bibitem[Qiu et~al.(2026)Qiu, Li, Zhang, Gong, and Tan]{qiu2026opd}
Chenhao Qiu, Dawei Li, Yechao Zhang, Lei Gong, and Zhen Tan.
\newblock Opd-aha: From linguistic momentum to visual reflection in multimodal on-policy distillation.
\newblock \emph{arXiv preprint arXiv:2609.16459}, 2026.

\bibitem[Qu et~al.(2026)Qu, Zhang, Kong, Shang, Chen, Ban, Qiu, and Dai]{spot}
Zikun Qu, Min Zhang, Mingze Kong, Zhiwei Shang, Zhengyu Chen, Yikun Ban, Shuang Qiu, and Zhongxiang Dai.
\newblock Spot: Sparse probing and outcome calibration for on-policy distillation.
\newblock \emph{arXiv preprint arXiv:2608.04419}, 2026.

\bibitem[Ross et~al.(2011)Ross, Gordon, and Bagnell]{ross2011dagger}
Stephane Ross, Geoffrey Gordon, and Drew Bagnell.
\newblock A reduction of imitation learning and structured prediction to no-regret online learning.
\newblock In \emph{Proceedings of the Fourteenth International Conference on Artificial Intelligence and Statistics}, pages 627--635. PMLR, 2011.

\bibitem[Setlur et~al.(2025)Setlur, Nagpal, Fisch, Geng, Eisenstein, Agarwal, Agarwal, Berant, and Kumar]{setlur2025rewarding}
Amrith Setlur, Chirag Nagpal, Adam Fisch, Xinyang Geng, Jacob Eisenstein, Rishabh Agarwal, Alekh Agarwal, Jonathan Berant, and Aviral Kumar.
\newblock Rewarding progress: Scaling automated process verifiers for llm reasoning.
\newblock In \emph{International Conference on Learning Representations}, pages 60808--60838, 2025.

\bibitem[Shao et~al.(2024)Shao, Wang, Zhu, Xu, Song, Bi, Zhang, Zhang, Li, Wu, and Guo]{shao2024deepseekmath}
Zhihong Shao, Peiyi Wang, Qihao Zhu, Runxin Xu, Junxiao Song, Xiao Bi, Haowei Zhang, Mingchuan Zhang, Y.~K. Li, Y. Wu, and Daya Guo.
\newblock {DeepSeekMath}: Pushing the limits of mathematical reasoning in open language models.
\newblock \emph{arXiv preprint arXiv:2402.03300}, 2024.

\bibitem[Stanton et~al.(2021)Stanton, Izmailov, Kirichenko, Alemi, and Wilson]{stanton2021distillation}
Samuel Stanton, Pavel Izmailov, Polina Kirichenko, Alexander~A. Alemi, and Andrew~Gordon Wilson.
\newblock Does knowledge distillation really work?
\newblock In \emph{Advances in Neural Information Processing Systems}, pages 6906--6919, 2021.

\bibitem[Wang et~al.(2024)Wang, Li, Shao, Xu, Dai, Li, Chen, Wu, and Sui]{wang2024math}
Peiyi Wang, Lei Li, Zhihong Shao, Runxin Xu, Damai Dai, Yifei Li, Deli Chen, Yu Wu, and Zhifang Sui.
\newblock Math-shepherd: Verify and reinforce llms step-by-step without human annotations.
\newblock In \emph{Proceedings of the 62nd Annual Meeting of the Association for Computational Linguistics (Volume 1: Long Papers)}, pages 9426--9439, 2024.

\bibitem[Wang et~al.(2025{\natexlab{a}})Wang, Yu, Gao, Zheng, Liu, Lu, Dang, Chen, Yang, Zhang, Liu, Yang, Zhao, Yue, Song, Yu, Huang, and Lin]{wang2025beyond}
Shenzhi Wang, Le Yu, Chang Gao, Chujie Zheng, Shixuan Liu, Rui Lu, Kai Dang, Xiong-Hui Chen, Jianxin Yang, Zhenru Zhang, Yuqiong Liu, An Yang, Andrew Zhao, Yang Yue, Shiji Song, Bowen Yu, Gao Huang, and Junyang Lin.
\newblock Beyond the 80/20 rule: High-entropy minority tokens drive effective reinforcement learning for {LLM} reasoning.
\newblock In \emph{Advances in Neural Information Processing Systems}, pages 115452--115486. Curran Associates, Inc., 2025{\natexlab{a}}.

\bibitem[Wang et~al.(2025{\natexlab{b}})Wang, Gao, Gu, Pu, Cui, Wei, Liu, Jing, Ye, Shao, et~al.]{wang2025internvl3}
Weiyun Wang, Zhangwei Gao, Lixin Gu, Hengjun Pu, Long Cui, Xingguang Wei, Zhaoyang Liu, Linglin Jing, Shenglong Ye, Jie Shao, et~al.
\newblock Internvl3. 5: Advancing open-source multimodal models in versatility, reasoning, and efficiency.
\newblock \emph{arXiv preprint arXiv:2508.18265}, 2025{\natexlab{b}}.

\bibitem[Xiao et~al.(2026)Xiao, Xia, Yang, Gao, Shen, Zhang, He, Lou, Luo, Wang, et~al.]{xiao2026mimo}
Bangjun Xiao, Bingquan Xia, Bo Yang, Bofei Gao, Bowen Shen, Chen Zhang, Chenhong He, Chiheng Lou, Fuli Luo, Gang Wang, et~al.
\newblock Mimo-v2-flash technical report.
\newblock \emph{arXiv preprint arXiv:2601.02780}, 2026.

\bibitem[Xie et~al.(2026)Xie, Xue, Wu, Li, Wang, Hu, Liu, and Zhang]{xie2026adakd}
Xurong Xie, Zhucun Xue, Jiafu Wu, Jian Li, Yabiao Wang, Xiaobin Hu, Yong Liu, and Jiangning Zhang.
\newblock {LLM}-oriented token-adaptive knowledge distillation.
\newblock In \emph{Proceedings of the AAAI Conference on Artificial Intelligence}, pages 34070--34078, 2026.

\bibitem[Xu et~al.(2026)Xu, Sang, Zhou, He, Wang, and Geramifard]{xu2026tip}
Yuanda Xu, Hejian Sang, Zhengze Zhou, Ran He, Zhipeng Wang, and Alborz Geramifard.
\newblock Tip: Token importance in on-policy distillation.
\newblock \emph{arXiv preprint arXiv:2604.14084}, 2026.

\bibitem[Yang et~al.(2025)Yang, Li, Yang, Zhang, Hui, Zheng, Yu, Gao, Huang, Lv, et~al.]{yang2025qwen3}
An Yang, Anfeng Li, Baosong Yang, Beichen Zhang, Binyuan Hui, Bo Zheng, Bowen Yu, Chang Gao, Chengen Huang, Chenxu Lv, et~al.
\newblock Qwen3 technical report.
\newblock \emph{arXiv preprint arXiv:2505.09388}, 2025.

\bibitem[Yang et~al.(2026)Yang, Wan, Xiong, Chen, and Tsang]{r2opd}
Chen Yang, Haiyuan Wan, Rengrong Xiong, Yize Chen, and Danny~HK Tsang.
\newblock Beyond imitation: Filtering on-policy distillation by reasoning progress.
\newblock \emph{arXiv preprint arXiv:2608.19408}, 2026.

\bibitem[Yu et~al.(2026)Yu, Zhang, Zhu, Yuan, Zuo, Yue, Dai, Fan, Liu, Liu, et~al.]{yu2026dapo}
Qiying Yu, Zheng Zhang, Ruofei Zhu, Yufeng Yuan, Xiaochen Zuo, Yu Yue, Weinan Dai, Tiantian Fan, Gaohong Liu, Lingjun Liu, et~al.
\newblock Dapo: An open-source llm reinforcement learning system at scale.
\newblock \emph{Advances in Neural Information Processing Systems}, 38:\penalty0 113222--113244, 2026.

\bibitem[Zeng et~al.(2026)Zeng, Lv, Hou, Du, Zheng, Chen, Yin, Ge, Huang, Xie, et~al.]{zeng2026glm}
Aohan Zeng, Xin Lv, Zhenyu Hou, Zhengxiao Du, Qinkai Zheng, Bin Chen, Da Yin, Chendi Ge, Chenghua Huang, Chengxing Xie, et~al.
\newblock Glm-5: from vibe coding to agentic engineering.
\newblock \emph{arXiv preprint arXiv:2602.15763}, 2026.

\bibitem[Zhang et~al.(2024)Zhang, Jiang, Zhang, Lin, Guo, Qiu, Zhou, Lu, Chang, Qiao, Gao, and Li]{zhang2024mathverse}
Renrui Zhang, Dongzhi Jiang, Yichi Zhang, Haokun Lin, Ziyu Guo, Pengshuo Qiu, Aojun Zhou, Pan Lu, Kai-Wei Chang, Yu Qiao, Peng Gao, and Hongsheng Li.
\newblock {MathVerse}: Does your multi-modal {LLM} truly see the diagrams in visual math problems?
\newblock In \emph{European Conference on Computer Vision (ECCV)}, pages 169--186, 2024.

\bibitem[Zhang et~al.(2026)Zhang, Wang, Xu, Wang, Zhou, Wang, Wang, Xiao, and Zhou]{gcopd}
Zhu Zhang, Jixun Wang, Xiaoang Xu, Xiaorong Wang, Zihan Zhou, Zhiyuan Wang, Shuo Wang, Chaojun Xiao, and Yuezhi Zhou.
\newblock Beyond teacher likelihood: Group-calibrated on-policy distillation for long-context reasoning.
\newblock \emph{arXiv preprint arXiv:2608.19181}, 2026.

\bibitem[Zou et~al.(2025)Zou, Guo, Yang, Zhang, Hu, and Zhang]{zou2025dynamath}
Chengke Zou, Xingang Guo, Rui Yang, Junyu Zhang, Bin Hu, and Huan Zhang.
\newblock {DynaMath}: A dynamic visual benchmark for evaluating mathematical reasoning robustness of vision language models.
\newblock In \emph{International Conference on Learning Representations}, 2025.

\end{thebibliography}
}

\clearpage
\maketitlesupplementary
\appendix
\begingroup
\makeatletter
\let\appendix@addcontentsline\addcontentsline
\renewcommand{\addcontentsline}[3]{%
  \def\appendix@tocname{toc}%
  \def\appendix@requestedfile{#1}%
  \ifx\appendix@requestedfile\appendix@tocname
    \appendix@addcontentsline{apx}{#2}{#3}%
  \else
    \appendix@addcontentsline{#1}{#2}{#3}%
  \fi
}
\setcounter{tocdepth}{2}
\begingroup\nolinenumbers
\renewcommand*{\numberline}[1]{\hb@xt@\@tempdima{\hfil#1\hskip 1em}}%
\renewcommand*{\l@section}[2]{%
  \ifnum\c@tocdepth>\z@
    \addpenalty\@secpenalty
    \addvspace{1.0em \@plus\p@}%
    \setlength\@tempdima{1.9em}%
    \begingroup
      \parindent\z@ \rightskip\@pnumwidth
      \parfillskip -\@pnumwidth
      \leavevmode\bfseries
      \advance\leftskip\@tempdima
      \hskip -\leftskip
      #1\nobreak\hfil
      \nobreak\hb@xt@\@pnumwidth{\hss #2\kern-\p@\kern\p@}\par
    \endgroup
  \fi}%
\renewcommand*{\l@subsection}{\@dottedtocline{2}{1.5em}{2.6em}}%
\noindent\makebox[\columnwidth][l]{%
  \begin{minipage}{\textwidth}
    \section*{Appendix Contents}
    \@starttoc{apx}
  \end{minipage}%
}
\par\endgroup
\makeatother

\setcounter{topnumber}{4}
\setcounter{totalnumber}{6}
\setcounter{dbltopnumber}{4}
\renewcommand{\topfraction}{0.85}
\renewcommand{\dbltopfraction}{0.85}
\renewcommand{\textfraction}{0.15}
\renewcommand{\floatpagefraction}{0.75}
\renewcommand{\dblfloatpagefraction}{0.75}
\setlength{\textfloatsep}{10pt plus 2pt minus 2pt}
\setlength{\dbltextfloatsep}{10pt plus 2pt minus 2pt}
\setlength{\floatsep}{10pt plus 2pt minus 2pt}
\setlength{\dblfloatsep}{10pt plus 2pt minus 2pt}

\twocolumn[{%
\begin{minipage}{\textwidth}
\centering
\captionof{table}{\cl{\textbf{Experimental setups for the empirical analyses (\autoref{fig:motivation}(b) and \autoref{fig:top1_top2_outcomes}).} Configurations for the single-token rescue analysis on Qwen3-1.7B-Base and the post-OPD preference--outcome analysis across Q1--Q4 regimes on MATH500.}}
\label{tab:app_empirical_setup}
\vspace{4pt}
\small
\setlength{\tabcolsep}{7pt}
\renewcommand{\arraystretch}{1.04}
\begin{tabular*}{\textwidth}{@{\extracolsep{\fill}}lcc@{}}
\toprule
\cl{\textbf{Setting}} & \cl{\textbf{Single-Token Rescue (\autoref{fig:motivation}(b))}} & \cl{\textbf{Post-OPD Analysis (\autoref{fig:top1_top2_outcomes})}}\\
\midrule
\cl{Benchmark} & \cl{MATH500 (500 problems)} & \cl{MATH500 (500 problems)}\\
\cl{Teacher} & \cl{Qwen3-8B} & \cl{Qwen3-8B}\\
\cl{Student} & \cl{Qwen3-1.7B-Base} & \cl{Qwen3-1.7B (OPD, 2 epochs, step 116)}\\
\cl{Prefix selection} & \cl{9 progress levels (10\%--90\%)} & \cl{1 per Q1--Q4 score ($1 \le t \le 4{,}095$)}\\
\cl{Forced candidates} & \cl{Teacher Top-1--4} & \cl{Teacher Top-1, Top-2}\\
\cl{Decoding} & \cl{Greedy} & \cl{Sampling (temp 1.0, top-$p$ 0.8)}\\
\cl{Continuations / candidate} & \cl{1 (greedy)} & \cl{16}\\
\cl{Max response length} & \cl{8,192} & \cl{8,192}\\
\cl{Metric} & \cl{Oracle rescue rate (5,000 bootstrap)} & \cl{Top-1 vs.\ Top-2 win/tie/loss}\\
\bottomrule
\end{tabular*}
\end{minipage}
\vspace{10pt}
}]

\section{Experimental Details for Empirical Analysis}
\label{app:A_empirical_details}
\label{app:empirical_details}

\subsection{Single-Token Rescue Analysis}
\autoref{tab:app_empirical_setup} summarizes the setup for \autoref{fig:motivation}(b). \cl{We reuse the original greedy responses of Qwen3-1.7B-Base \cite{yang2025qwen3} on MATH500 \cite{math,lightman2023lets} and branch independently at nine progress levels $p \in \{10, \dots, 90\}\%$ (\ie{} at token position $t = \max(1, \lceil pL/100 \rceil)$ of a length-$L$ response). At each prefix, we force the teacher's Top-1 non-special token and let the student continue greedily.
The failed problems form the failure set $\mathcal{F}_p$, containing 257--267 of the 500 problems depending on $p$.
For each problem in $\mathcal{F}_p$, we replace the forced token with each Top-2--4 candidate at the same prefix, and the rescue rate $R_p$ is the fraction of $\mathcal{F}_p$ solved by at least one of these three branches (oracle coverage rather than single-candidate accuracy). Since $\mathcal{F}_p$ differs across levels, the trend over $p$ reflects both the position and the conditioning set. 
To quantify uncertainty in \autoref{fig:motivation}(b), we draw 5,000 bootstrap resamples of the 500 problems (shared across levels) and each boxplot shows the median, interquartile range (IQR), and 95\% confidence interval of $R_p$.
}

\subsection{Post-OPD Preference--Outcome Analysis}
\cl{\autoref{tab:app_empirical_setup} also summarizes the setup for \autoref{fig:top1_top2_outcomes}.} We sample one response per MATH500 problem from the vanilla-OPD \cite{agarwal2024policy} student and compute $H_S(h)$ and $G(h)$ (\autoref{eq:two_axis}) over non-special positions ($t \le 4{,}095$), converting them into pool-wide percentile ranks $p_H$ and $p_G$. For each problem, we select the top-scoring prefix along Q1 ($p_H + p_G$), Q2 ($p_H - p_G$), Q3 ($p_G - p_H$), and Q4 ($-p_H - p_G$), force the teacher's Top-1 and Top-2 non-special tokens separately, and sample $16$ continuations per candidate to report win/tie/loss proportions of $\Delta = \widehat{Q}_{\mathrm{Top1}} - \widehat{Q}_{\mathrm{Top2}}$.

\subsection{Token Shares by Entropy--KL Divergence Regime}
\label{app:token_regime_distribution}

\cl{To empirically complement \autoref{fig:analysis_2}, we measure token shares across Q1--Q4 over 21,407,905 valid response tokens collected from three checkpoints along vanilla OPD training on MATH: the initial Qwen3-1.7B-Base model (step 0) and vanilla OPD checkpoints after one and two epochs (steps 58 and 116). For each checkpoint, we sample one response per problem across the 7,424 MATH training problems and evaluate $H_S$ and $G$ against the fixed Qwen3-8B teacher.}

\cl{We divide positions using token-weighted pooled medians, $\tau_H \approx 7.36\times10^{-4}$ and $\tau_G \approx 3.56\times10^{-3}$, defining high values by $\geq$ and low values by $<$. As shown in \autoref{fig:app_token_regime_shares}, Q1 and Q4 together contain 93.24\% of these tokens, while Q2 and Q3 each contain 3.38\%. Since both thresholds are marginal medians, opposite quadrants have equal shares by construction. The small Q2 share reflects a strong positive association between student entropy and KL divergence, so Q2 prefixes are rare. These median thresholds are used only for this descriptive breakdown, whereas prefix selection during training uses the threshold-free continuous score in \autoref{eq:q2_score}.}

\begin{figure}[!htbp]
\centering
\includegraphics[width=\columnwidth]{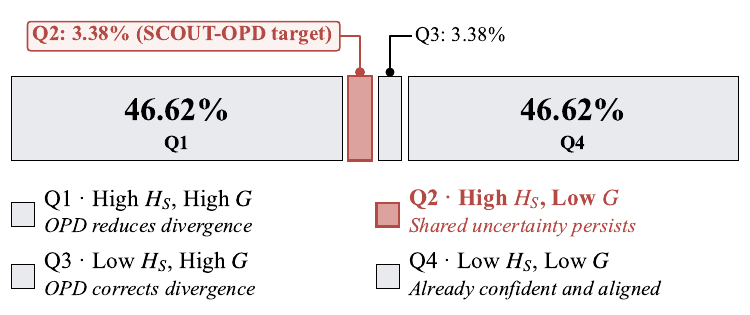}
\caption{\cl{\textbf{Token distribution across entropy--KL regimes.} Empirical shares of 21.4M valid response tokens partitioned by pooled medians of $H_S$ and $G$; high-entropy, low-divergence Q2 tokens (red) account for only 3.38\% of positions.}}
\label{fig:app_token_regime_shares}
\end{figure}

\FloatBarrier

\section{Proofs and Theoretical Analysis}
\label{app:B_proofs}
\label{app:proofs}

\subsection{Proof of the Local Utility Bound}
\label{app:local_bound}
Fix a selected prefix $h$, candidate set $\mathcal{A}_h = \{a_1, \dots, a_K\}$ \cl{($K \ge 1$), positive draw counts $n_i \in \mathbb{Z}_{>0}$, $\delta \in (0,1)$, $\epsilon \ge 0$,} and continuation policy $S$ prior to observing \cl{scouting} outcomes \cl{(with $\log$ denoting the natural logarithm throughout)}. Because the $n_i$ continuation outcomes for each $a_i$ are independent $\mathrm{Bernoulli}(Q_i)$ draws, Hoeffding's inequality \cite{hoeffding} gives
\begin{equation}
\Pr\!\left(|\widehat{Q}_i - Q_i| > \rho_i\right) \le \frac{\delta}{K}, \quad \rho_i = \sqrt{\frac{\log(2K/\delta)}{2n_i}}.
\end{equation}
Applying a union bound across $i \in \{1, \dots, K\}$ (without requiring independence across candidates) and clipping to $[0, 1]$ yields $\Pr(\forall i,\, Q_i \in [L_i, U_i]) \ge 1 - \delta$. On this joint coverage event, minimizing $d_i q_i$ over $q_i \in [L_i, U_i]$ attains $d_i L_i$ for $d_i \ge 0$ and $d_i U_i$ for $d_i < 0$. Thus, $d^\top Q \ge g_h(d)$ holds simultaneously for all $d \in \mathbb{R}^K$, including the outcome-dependent shift $d = \pi_P - \pi_T$ (\autoref{eq:tilt}). Since $g_h(\alpha d) = \alpha g_h(d)$ for $\alpha \ge 0$, \autoref{eq:retention} selects the largest $\alpha_h \in [0, 1]$ satisfying $\alpha_h g_h(d) \ge -\epsilon$. Multiplying by the candidate mass \cl{$\mu_h \in (0, 1]$} bounds the expected continuation utility change at $h$:
\begin{equation}
\begin{aligned}
\mu_h (\pi_R - \pi_T)^\top Q &= \mu_h \alpha_h d^\top Q \\
&\ge \mu_h \alpha_h g_h(d) \ge -\mu_h \epsilon,
\end{aligned}
\end{equation}
which holds with probability at least $1 - \delta$. The probability is over the continuation draws conditional on the fixed prefix, candidates, and rollout policy. The guarantee concerns the utility of the corrected target under this frozen policy; it does not assert monotonic improvement of the subsequently optimized student or simultaneous coverage over all training updates.

\subsection{Uncertainty Penalty and Limiting Cases}
\label{app:limiting_cases}

Let $\bar{q}_i = (L_i + U_i)/2$ and $v_i = (U_i - L_i)/2$ denote the midpoint and half-width of $[L_i, U_i]$. Substituting $L_i = \bar{q}_i - v_i$ and $U_i = \bar{q}_i + v_i$ into \autoref{eq:worst_case} gives
\begin{equation}
g_h(d) = d^\top \bar{q} - \sum_{i=1}^K |d_i| v_i,
\end{equation}
which evaluates the shift at interval midpoints while penalizing probability movement along high-uncertainty candidates. Under our default \cl{scouting} setup ($K=4$, $n_i=4$, $\delta=0.1$), the unclipped radius is $\rho_i \approx 0.740$; clipping to $[0, 1]$ preserves candidate-specific half-widths $v_i$ while maintaining $(1-\delta)$ coverage. Because $\pi_R - \pi_T = \alpha_h d$ with $\alpha_h \in [0, 1]$, risk control scales step magnitude ($\mathrm{TV}(\pi_R, \pi_T) = \alpha_h \mathrm{TV}(\pi_P, \pi_T)$) without altering shift direction, and abstains ($\alpha_h = 0$, $\pi_R = \pi_T$) when $\epsilon = 0$ and $g_h(d) < 0$. In the vacuous-interval limit where $[L_i, U_i] = [0, 1]$ for all $i$ ($\bar{q}_i = 0.5$, $v_i = 0.5$), $\sum_{i=1}^K d_i = 0$ implies $g_h(d) = -\frac{1}{2}\|d\|_1 = -\mathrm{TV}(\pi_P, \pi_T)$, reducing \autoref{eq:retention} to a uniform total-variation budget $\mathrm{TV}(\pi_R, \pi_T) \le \epsilon$. When all empirical success rates are equal, the exponential tilt leaves the teacher prior unchanged, so $d=0$ and no correction is applied. The same identity holds at $\beta=0$.

\subsection{Exact Reverse-KL Difference and Its Gradient}
\label{app:kl_gradient}

By construction, $\widetilde{T}(v \mid h) = T(v \mid h)$ for $v \notin \mathcal{A}_h$, whereas $T(a_i \mid h) = \mu_h \pi_{T,i}$ and $\widetilde{T}(a_i \mid h) = \mu_h \pi_{R,i}$ for $a_i \in \mathcal{A}_h$. \cl{For any softmax teacher $T$, $T(a_i \mid h) > 0$ implies $\mu_h \in (0,1]$ and $\pi_{T,i} > 0$ for all $i$; since $\beta \ge 0$ and $\widehat{Q}_i \in [0,1]$, $\exp(\beta \widehat{Q}_i) \in [1, e^\beta]$ yields $\pi_{P,i} > 0$, and the convex combination $\pi_R = (1-\alpha_h)\pi_T + \alpha_h\pi_P$ ($\alpha_h \in [0,1]$) satisfies $\pi_R \in \Delta^{K-1}$ with $\pi_{R,i} \ge \min(\pi_{T,i}, \pi_{P,i}) > 0$. Thus every ratio $\pi_{T,i}/\pi_{R,i}$ is strictly positive and finite.} Subtracting the two reverse KL divergences cancels student entropy, all non-candidate terms, and the shared mass $\mu_h$:
\begin{equation}
\begin{aligned}
&D_{\mathrm{KL}}(p_\theta \,\|\, \widetilde{T}) - D_{\mathrm{KL}}(p_\theta \,\|\, T) \\
&\quad= \sum_{v \in V} p_\theta(v \mid h) \log \frac{T(v \mid h)}{\widetilde{T}(v \mid h)} \\
&\quad= \sum_{i=1}^K p_\theta(a_i \mid h) \log \frac{\pi_{T,i}}{\pi_{R,i}},
\end{aligned}
\end{equation}
recovering \autoref{eq:kl_diff}. \cl{With} detached coefficients $c_v = \log(\pi_{T,i} / \pi_{R,i})$ for $v = a_i \in \mathcal{A}_h$ and $c_v = 0$ for $v \notin \mathcal{A}_h$, differentiating $\Delta\ell(h; \theta) = \sum_{v \in V} p_\theta(v \mid h) c_v$ with respect to full-vocabulary logits $z_v$ ($v \in V$) gives
\begin{equation}
\frac{\partial \Delta\ell(h; \theta)}{\partial z_v} = p_\theta(v \mid h)\!\left(c_v - \sum_{v' \in V} p_\theta(v' \mid h) c_{v'}\right).
\end{equation}
When $\pi_R = \pi_T$, $c_v = 0$ for all $v \in V$, so both $\Delta\ell(h; \theta)$ and its gradient vanish identically. When $\pi_R \neq \pi_T$, non-candidate logits ($v \notin \mathcal{A}_h$) \cl{in general} still receive gradients through the normalization term $\sum_{v' \in V} p_\theta(v' \mid h) c_{v'}$, requiring $p_\theta(\cdot \mid h)$ to remain normalized over the full vocabulary~$V$.

\subsection{Comparison with Branch Cross-Entropy}
\label{app:branch_ce}
While both SPOT \cite{spot} and \name{} \cl{use student continuations} to construct teacher-anchored local targets over $\mathcal{A}_h$, their training objectives differ fundamentally. Let $\mu_\theta(h) = \sum_{i=1}^K p_\theta(a_i \mid h)$ denote the student's total candidate mass and $\pi_{\theta,i} = p_\theta(a_i \mid h) / \mu_\theta(h)$ its normalized within-candidate distribution. Applying branch-level cross-entropy against a detached normalized target $\tilde{\pi}$ over $\mathcal{A}_h$ decomposes as
\begin{equation}
\begin{aligned}
-\sum_{i=1}^K \tilde{\pi}_i \log p_\theta(a_i \mid h)
&= -\log \mu_\theta(h) + H(\tilde{\pi}) \\
&\quad + D_{\mathrm{KL}}\!\left(\tilde{\pi} \,\|\, \pi_\theta\right),
\end{aligned}
\end{equation}
\cl{where $H(\tilde{\pi}) = -\sum_{i=1}^K \tilde{\pi}_i \log \tilde{\pi}_i$ denotes the unnormalized Shannon entropy (in nats).} Beyond matching relative candidate shape via forward KL, the $-\log \mu_\theta(h)$ term unconditionally drives $\mu_\theta(h) \to 1$, suppressing non-candidate tokens $v \notin \mathcal{A}_h$ even when $\mu_h < 1$ and $\tilde{\pi} = \pi_T$. In contrast, \name{} preserves teacher candidate mass $\mu_h$ in $\widetilde{T}$ and optimizes the reverse-KL difference $\Delta\ell(h; \theta)$, maintaining directional consistency with OPD and ensuring zero gradient whenever $\pi_R = \pi_T$.

\section{Training and Cost Details}
\label{app:C_protocol}
\label{app:protocol}

\subsection{Training Details}
\label{app:training}

\cl{\noindent\textbf{Models and training data.} We use Qwen3-8B as the fixed teacher and initialize students from Qwen3-0.6B-Base, Qwen3-1.7B-Base, and Qwen3-4B-Base \cite{yang2025qwen3}. Following EOPD \cite{jin2026entropy}, we train the 0.6B and 1.7B students on MATH \cite{math} (3 epochs) and the 4B student on DAPO-Math-14k \cite{yu2026dapo} (2 epochs). Of the 7,500 MATH training problems, 7,493 fit the 1,024-token prompt limit after applying the teacher tokenizer and chat template (overlong questions are excluded rather than truncated). Shuffling and dropping the incomplete final batch gives 58 full batches of 128 problems per epoch (174 outer updates and 22,272 main trajectories across three epochs, before scouting suffixes). The 4B runs apply the same prompt-length filtering to DAPO-Math-14k, and all runs at a given scale share the same filtered training set.}

\cl{\noindent\textbf{Execution setup.} Training runs on four high-performance GPUs with fully sharded data parallelism and gradient checkpointing. Throughout each update, the teacher remains fixed and the rollout student is frozen while collecting on-policy trajectories and scouting continuations. SPOT \cite{spot}, GC-OPD \cite{gcopd}, OPDVR \cite{opdvr}, and \name{} are trained and evaluated locally, and all reported training costs are measured from local runs.}

\cl{\noindent\textbf{Hyperparameters.} \autoref{tab:app_kd_hyperparameters} and \autoref{tab:app_onpolicy_hyperparameters} summarize the off-policy KD and on-policy training hyperparameters, following EOPD's training settings \cite{jin2026entropy}. In \autoref{tab:app_scout_hyperparameters}, we further list the default target-correction parameters ($M, K, n, \beta, \delta, \epsilon, \lambda$) together with additional \name{} settings for prompt length, top-$k$, gradient clipping, and default training seed.}

\begin{table}[!hb]
\centering
\caption{\cl{\textbf{Off-policy KD hyperparameters.} Training settings for the off-policy knowledge distillation baseline.}}
\label{tab:app_kd_hyperparameters}
\small
\setlength{\tabcolsep}{5pt}
\renewcommand{\arraystretch}{1.06}
\begin{tabular}{@{}lr@{}}
\toprule
\textbf{Hyperparameter} & \textbf{Value}\\
\midrule
Learning rate & $10^{-5}$\\
LR scheduler & cosine\\
Optimizer & AdamW\\
CE loss weight & 0.5\\
Forward-KL loss weight & 0.5\\
Training batch size & 128\\
Training epochs & 3\\
Cutoff length & 4,096\\
Top-$k$ for forward KL & 16\\
\bottomrule
\end{tabular}
\end{table}

\begin{table}[!t]
\centering
\caption{\cl{\textbf{On-policy training hyperparameters.} Settings shared by OPD/EOPD, GRPO, and \name{}. Method-specific values are noted in parentheses. ``Samples per prompt'' counts main on-policy rollouts, separate from scouting continuations.}}
\label{tab:app_onpolicy_hyperparameters}
\small
\setlength{\tabcolsep}{5pt}
\renewcommand{\arraystretch}{1.06}
\begin{tabular}{@{}lr@{}}
\toprule
\textbf{Hyperparameter} & \textbf{Value}\\
\midrule
Learning rate & $3\times10^{-6}$\\
LR scheduler & cosine\\
Optimizer & AdamW\\
Training batch size & 128\\
\cl{Minibatch size} & 32\\
Samples per prompt & \cl{1 (GRPO: 8)}\\
\cl{Temperature} & 1.0\\
\cl{Top-$p$} & 1.0\\
Max response length & 4,096\\
Top-$k$ for forward KL & \cl{16 (EOPD only)}\\
Training epochs & \cl{3 (MATH), 2 (DAPO)}\\
\bottomrule
\end{tabular}
\end{table}

\subsection{Prefix Selection and Outcome Scouting}
\label{app:probing}
\cl{For the batch-global selector in \autoref{eq:q2_score}, we exclude prompts, padding, and special tokens, and require at least one token of continuation budget ($1\leq t\leq4{,}095$). Within the resulting pool of $N$ eligible positions, percentiles are rank-based, $(r-1)/(N-1)$ for average rank $r$, with ties broken deterministically. Selecting the top $M$ positions across the batch allows multiple interventions within the same response. As visualized in \autoref{fig:app_selected_prefixes}, the 696 prefixes selected across 174 updates at 1.7B concentrate in the high-entropy, low-KL corner and toward early response positions.}

\cl{At each selected prefix $h_t=(x,y_{<t})$, $\mathcal{A}_h$ takes the teacher's top-$K$ valid non-special tokens, and the frozen student samples $n$ independent continuations per candidate under the training decoding settings. Because the prefix and forced token count toward the 4,096-token response cap, each continuation generates at most $4{,}096-t$ new tokens. Under the default $M=K=n=4$, each outer update therefore adds at most $64$ suffix generations. Final-answer verification supplies the Bernoulli outcomes without teacher generation or judging. Scouting suffixes provide target evidence only and are not added as training trajectories, and detaching the calibrated target blocks gradients through selection, sampling, verification, and $\alpha_h$.}

\begin{figure*}[!t]
\centering
\includegraphics[width=0.94\textwidth]{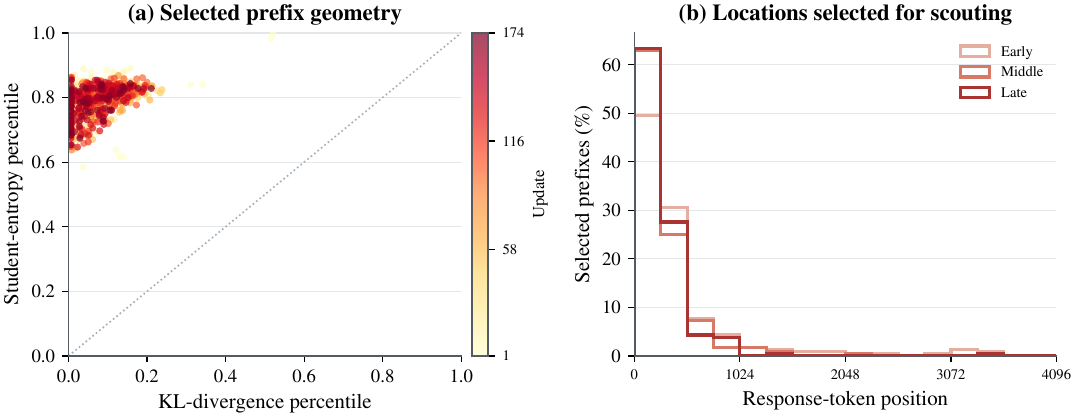}
\caption{\cl{\textbf{Prefixes selected by batch-global Q2 scouting at 1.7B.} (a) Batch-wide KL and student-entropy percentiles of the 696 prefixes selected across 174 updates ($M=K=n=4$), colored by update index. (b) Response-position distribution across Early (updates 1--58), Middle (59--116), and Late (117--174) stages. Selected prefixes concentrate in the high-entropy, low-KL corner and toward early reasoning steps.}}
\label{fig:app_selected_prefixes}
\end{figure*}

\subsection{Ablation Configurations}
\label{app:ablations}
\cl{In the allocation ablation (\autoref{tab: Prefix selection batch-versus-rollout allocation at 1.7B}), R4 computes percentiles over the same eligible batch pool as B4, but selects up to four positions per response. Across 128 responses, R4 can intervene on up to 512 positions per update, so B4 and R4 differ in total scouting budget as well as allocation scope.}

\cl{In the target-correction ablation (\autoref{tab: Target correction}), the Fixed baseline sets $\pi_F=\pi_T+\alpha_F(\pi_P-\pi_T)$ with $\alpha_F\approx 0.5658$, calibrated prior to training to match Risk's aggregate full-vocabulary TV displacement over a set $\mathcal{D}$ of 32 prefixes from the first eight updates of a prior continuous-Q2 run:}
\begin{equation}
\alpha_F=
\frac{\sum_{h\in\mathcal D}\mu_h\alpha_h\,\mathrm{TV}(\pi_{P,h},\pi_{T,h})}
{\sum_{h\in\mathcal D}\mu_h\,\mathrm{TV}(\pi_{P,h},\pi_{T,h})}.
\end{equation}
\cl{This calibration uses only training-time scouting outcomes, not benchmark scores. TV-only corresponds to the vacuous-interval limit $[L_i,U_i]=[0,1]$ in \autoref{app:limiting_cases}, yielding $\alpha_{\mathrm{TV}}=\min(1,\epsilon/\mathrm{TV}(\pi_P,\pi_T))$ (with $\alpha_{\mathrm{TV}}=1$ when $\pi_P=\pi_T$).}

\begin{figure*}[!t]
\centering
\includegraphics[width=\textwidth]{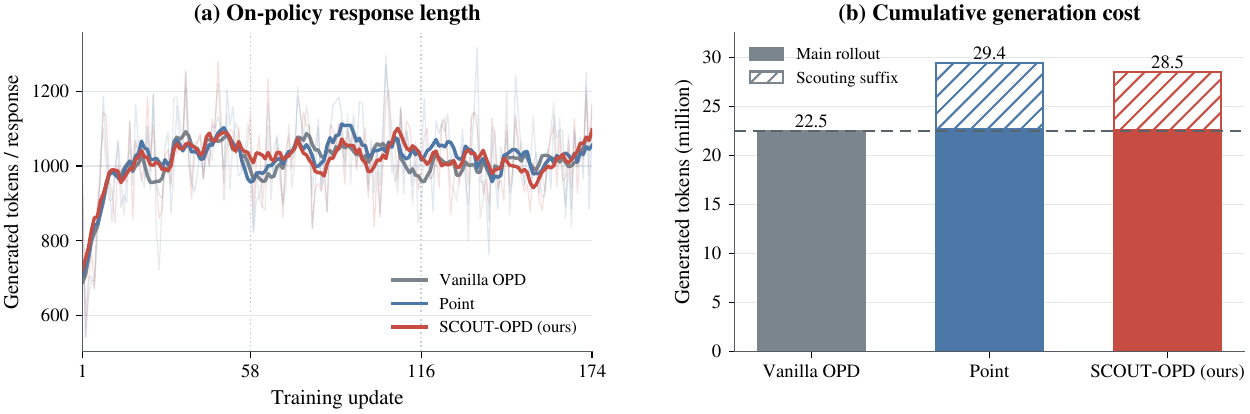}
\caption{\cl{\textbf{On-policy response length and token generation cost at 1.7B.} Comparison of vanilla OPD, Point, and \name{} across 174 updates. (a) Mean main-rollout length per update (raw values and 9-update moving averages). (b) Cumulative generated tokens split into main rollouts and scouting suffixes, with the dashed line marking vanilla OPD. Main-response lengths remain nearly identical across methods.}}
\label{fig:app_generation_cost}
\end{figure*}

\begin{table}[!t]
\centering
\caption{\cl{\textbf{Additional \name{} training and target-correction hyperparameters.} Default outcome-scouting, risk-constrained calibration, and additional rollout/optimization settings used across mathematical-reasoning experiments.}}
\label{tab:app_scout_hyperparameters}
\small
\setlength{\tabcolsep}{5pt}
\renewcommand{\arraystretch}{1.06}
\begin{tabular}{@{}lr@{}}
\toprule
\textbf{Hyperparameter} & \textbf{Value}\\
\midrule
Selected prefixes per batch ($M$) & 4\\
Teacher candidates per prefix ($K$) & 4\\
Continuations per candidate ($n$) & 4\\
Outcome sensitivity ($\beta$) & 2\\
Confidence parameter ($\delta$) & 0.1\\
Local risk budget ($\epsilon$) & 0.05\\
Sparse-loss weight ($\lambda$) & 1\\
\cl{Max prompt length} & \cl{1,024}\\
\cl{Top-$k$} & \cl{$-1$}\\
\cl{Gradient-norm clipping} & \cl{1.0}\\
\cl{Default training seed} & \cl{17}\\
\bottomrule
\end{tabular}
\end{table}

\begin{table}[!t]
\centering
\caption{\cl{\textbf{Evaluation decoding settings.} Inference parameters shared across all six mathematical-reasoning benchmarks.}}
\label{tab:app_eval_protocol}
\small
\setlength{\tabcolsep}{5pt}
\renewcommand{\arraystretch}{1.06}
\begin{tabular}{@{}lr@{}}
\toprule
\textbf{Setting} & \textbf{Value}\\
\midrule
Evaluated checkpoint & Final\\
Samples per problem & 8\\
Temperature & 1.0\\
Top-$p$ & 0.8\\
Top-$k$ & $-1$\\
Max prompt length & 2,048\\
Max response length & 8,192\\
\bottomrule
\end{tabular}
\end{table}

\subsection{Computational Cost Accounting}
\label{app:cost}
\cl{We report training time in GPU-hours (GPUh, four times wall-clock hours on four GPUs) over active training operations---rollout generation and synchronization, full-vocabulary teacher scoring, outcome scouting and verification, and optimizer steps---excluding initialization, checkpointing, evaluation, and idle periods.} GFLOPs are dominant-matrix-multiplication estimates covering generation, teacher and rollout-policy scoring, and student forward/backward operations.

\cl{\autoref{fig:app_generation_cost}} complements that compute estimate with directly recorded token counts. \cl{Vanilla OPD generates 22.50 million main-rollout tokens, Point generates 22.75 million main tokens and 6.69 million scouting-suffix tokens, and \name{} generates 22.62 million main tokens and 5.90 million scouting-suffix tokens, confirming that the extra generated tokens come from scouting rather than longer main responses.}

\section{Evaluation Benchmarks and Protocol}
\label{app:D_datasets}
\label{app:datasets}
\label{app:evaluation}

\cl{\noindent\textbf{Evaluation benchmarks.} We evaluate on six mathematical-reasoning benchmarks without filtering or truncating any question: MATH500 \cite{math,lightman2023lets} (500 held-out MATH problems), AMC23 \cite{maa2023amc} (40 problems), AIME24 \cite{maa2024aime} and AIME25 \cite{maa2025aime} (30 problems each), the 674-problem English mathematics subset of OlympiadBench \cite{olympiadbench}, and HMMT60 \cite{hmmt2024feb,hmmt2025feb} (60 problems combining the February 2024 and February 2025 sets).}

\cl{\noindent\textbf{Decoding and grading.} \autoref{tab:app_eval_protocol} summarizes the decoding settings shared across all six benchmarks. Final answers are graded by Math-Verify on MATH500, AMC23, AIME24, and AIME25, by the Qwen2.5-Math grader on OlympiadBench, and by the EvalScope grader on HMMT60. Responses reaching the length cap are retained and graded from their available content, and unparseable or incorrect answers count as failures rather than being removed from the denominator.}

\cl{\noindent\textbf{Metrics.}} Let $c_{jr}\in\{0,1\}$ be the correctness of response $r$ to problem $j$ in a benchmark containing $N$ problems. The reported percentage metrics are
\begin{align}
\mathrm{Avg@8}&=\frac{100}{8N}\sum_{j=1}^{N}\sum_{r=1}^{8}c_{jr},\\
\mathrm{Pass@8}&=\frac{100}{N}\sum_{j=1}^{N}\mathbf1\!\left\{\sum_{r=1}^{8}c_{jr}>0\right\}.
\end{align}
Pass@8 is observed eight-sample solution coverage, without majority voting or answer reranking.
\FloatBarrier

\makeatletter
\newcommand{\apxkeep}[1]{\par\begingroup\setlength{\dimen@}{#1}%
  \vskip\z@\@plus\dimen@\penalty-100\vskip\z@\@plus-\dimen@
  \vskip\dimen@\penalty9999\vskip-\dimen@\vskip\z@skip\endgroup}
\newenvironment{appendixpanel}[1]{%
  \if@nobreak\nobreak\else\par\addvspace{5pt}\fi\begingroup
  \small\color{black}\setlength{\fboxsep}{4pt}%
  \clubpenalty=10000\widowpenalty=10000
  \noindent\colorbox{black}{%
    \parbox{\dimexpr\linewidth-2\fboxsep\relax}{%
      \bfseries\color{white}#1}}%
  \par\nobreak\vspace{4pt}\noindent\ignorespaces
}{%
  \par\nobreak\vspace{3pt}\hrule height 0.4pt\relax
  \endgroup\par\addvspace{5pt}\ignorespacesafterend
}
\makeatother

\section{Prompt Templates}
\label{app:E_prompts}
\label{app:prompts}

\subsection{Training Prompts}
\label{app:training_prompts}
Each mathematical-reasoning training example contains a single user message consisting of the original problem text \texttt{\{problem\}} followed by the fixed reasoning-and-answer instruction:
\begin{appendixpanel}{Training Prompt}
\ttfamily
\{problem\} Let's think step by step and output the final answer within \textbackslash boxed\{\}.
\end{appendixpanel}
\cl{The teacher's Qwen3 chat template is applied with a generation prompt and thinking disabled, retaining any empty thinking delimiters emitted by the template. Student and teacher scoring share the same tokenized context.}

\subsection{Evaluation Prompts}
\label{app:eval_prompts}
MATH500, AMC23, AIME24, and AIME25 retain the single-user-message template above, without few-shot demonstrations. \cl{HMMT60 uses the following template:}
\begin{appendixpanel}{HMMT60 Evaluation Prompt}
\ttfamily
Problem:\\
\{question\}\\[2pt]
Please reason step by step, and put your final answer within \textbackslash boxed\{\}.
\end{appendixpanel}
OlympiadBench preserves its original English mathematics instructions, including the expected answer type, units where applicable, and any multiple-answer requirements. For numerical-answer questions, its prescribed ending includes
\begin{appendixpanel}{OlympiadBench Answer Format}
\ttfamily
So the final answer is \textbackslash boxed\{answer\}.
\end{appendixpanel}
All six benchmarks apply the evaluated checkpoint's chat template \cl{with a generation prompt and thinking disabled.}

\subsection{Outcome-Scouting Input Format}
\label{app:continuation_input}
\cl{Each scouting continuation} resumes an existing assistant response at the selected token boundary. Its input is the concatenation
\begin{appendixpanel}{Outcome-Scouting Input}
\[
\underbrace{\text{chat-formatted problem}}_{x}\;\Vert\;
\underbrace{y_{<t}}_{\text{response prefix}}\;\Vert\;
\underbrace{a_i}_{\text{forced candidate}}.
\]
\end{appendixpanel}
\cl{The prefix and candidate are concatenated as token IDs, preserving the original tokenization and any leading space belonging to the candidate without inserting new user messages or chat-template boundaries. After the forced token, sampling proceeds freely over the student's vocabulary.}

\FloatBarrier
\setcounter{dbltopnumber}{3}
\section{Additional Experimental Results}
\label{app:F_additional_results}
\label{app:additional_results}

\newcommand{\AppendixTargetResults}{%
\begin{table*}[!tp]
\centering
\caption{\cl{\textbf{Per-benchmark target-correction ablation at 1.7B (\%).} Detailed six-benchmark breakdown of \autoref{tab: Target correction} under Q2 prefix selection ($M=4$, $K=4$, $n=4$). Bold indicates the best performance and underline indicates the second-best (including ties). {\footnotesize $^{\dagger}$OPD accuracy is taken from \autoref{tab: Main results on six mathematical reasoning benchmarks across three student scales}.}}}
\label{tab: Detailed target-correction results at 1.7B}
\begingroup
\SpotTableFont
\setlength{\tabcolsep}{1.05pt}
\renewcommand{\arraystretch}{1.08}
\begin{tabular*}{\textwidth}{@{\extracolsep{\fill}}l rrrrrr >{\columncolor{macrotint}}r @ {\hspace{5pt}} rrrrrr >{\columncolor{macrotint}}r @{}}
\toprule
\multirow{2}{*}{\textbf{Correction}} & \multicolumn{7}{c}{\textbf{Avg@8 (\%)}} & \multicolumn{7}{c}{\textbf{Pass@8 (\%)}}\\
\cmidrule(lr){2-8}\cmidrule(lr){9-15}
 & \shortstack{MATH\\500} & AMC23 & Olympiad & HMMT60 & AIME24 & AIME25 & Macro-6 & \shortstack{MATH\\500} & AMC23 & Olympiad & HMMT60 & AIME24 & AIME25 & Macro-6\\
\midrule
\rowcolor{gray!10}
OPD$^{\dagger}$ & 67.76 & 39.06 & 30.09 & 2.50 & 8.33 & 6.25 & \cellcolor{macrotint}25.67 & 84.80 & 70.00 & 51.56 & 5.00 & 20.00 & 16.67 & \cellcolor{macrotint}41.34\\
\midrule
Point & 67.93 & 38.44 & 33.09 & \underline{2.71} & \underline{9.17} & 6.25 & \cellcolor{macrotint}26.26 & 86.60 & 70.00 & 54.60 & \underline{8.33} & \underline{23.33} & 16.67 & \cellcolor{macrotint}43.26\\
Fixed & 67.80 & 40.00 & 33.31 & 1.88 & 7.92 & 6.25 & \cellcolor{macrotint}26.19 & \textbf{87.80} & \textbf{75.00} & \underline{55.49} & 3.33 & \underline{23.33} & 16.67 & \cellcolor{macrotint}43.60\\
TV-only & \underline{68.95} & \underline{40.31} & \underline{33.33} & 2.50 & \textbf{9.58} & \underline{6.67} & \cellcolor{macrotint}\underline{26.89} & \underline{87.40} & \underline{72.50} & \textbf{57.57} & 5.00 & \textbf{26.67} & \underline{20.00} & \cellcolor{macrotint}\underline{44.86}\\
\rowcolor{spotrow}
Risk (ours) & \textbf{69.05} & \textbf{41.88} & \textbf{33.53} & \textbf{2.92} & \textbf{9.58} & \textbf{7.50} & \cellcolor{macrotint}\textbf{27.41} & 87.20 & \underline{72.50} & 55.19 & \textbf{11.67} & \underline{23.33} & \textbf{23.33} & \cellcolor{macrotint}\textbf{45.54}\\
\bottomrule
\end{tabular*}
\endgroup
\end{table*}
}
\newcommand{\AppendixBudgetResults}{%
\begin{table*}[!tp]
\centering
\caption{\cl{\textbf{Per-benchmark scouting-budget ablation at 1.7B (\%).} Detailed six-benchmark breakdown of \autoref{tab: Scout budget}, varying batch-global selected prefixes $M$ under Q2 selection and risk-constrained correction ($K=4$, $n=4$). Bold indicates the best performance and underline indicates the second-best (including ties). {\footnotesize $^{\dagger}$OPD accuracy is taken from \autoref{tab: Main results on six mathematical reasoning benchmarks across three student scales}.}}}
\label{tab: Detailed probe-budget results at 1.7B}
\begingroup
\SpotTableFont
\setlength{\tabcolsep}{1.05pt}
\renewcommand{\arraystretch}{1.08}
\begin{tabular*}{\textwidth}{@{\extracolsep{\fill}}l rrrrrr >{\columncolor{macrotint}}r @ {\hspace{5pt}} rrrrrr >{\columncolor{macrotint}}r @{}}
\toprule
\multirow{2}{*}{\textbf{Prefixes / batch ($M$)}} & \multicolumn{7}{c}{\textbf{Avg@8 (\%)}} & \multicolumn{7}{c}{\textbf{Pass@8 (\%)}}\\
\cmidrule(lr){2-8}\cmidrule(lr){9-15}
 & \shortstack{MATH\\500} & AMC23 & Olympiad & HMMT60 & AIME24 & AIME25 & Macro-6 & \shortstack{MATH\\500} & AMC23 & Olympiad & HMMT60 & AIME24 & AIME25 & Macro-6\\
\midrule
\rowcolor{gray!10}
OPD$^{\dagger}$ & 67.76 & 39.06 & 30.09 & 2.50 & 8.33 & 6.25 & \cellcolor{macrotint}25.67 & 84.80 & \underline{70.00} & 51.56 & 5.00 & 20.00 & 16.67 & \cellcolor{macrotint}41.34\\
\midrule
1 & 67.45 & 38.13 & 33.12 & \textbf{3.13} & \underline{10.42} & \textbf{8.75} & \cellcolor{macrotint}26.83 & 86.00 & \underline{70.00} & \textbf{56.23} & \underline{10.00} & \underline{26.67} & \underline{20.00} & \cellcolor{macrotint}\underline{44.82}\\
2 & 68.40 & \underline{39.38} & 32.44 & 2.71 & \textbf{10.83} & \underline{7.92} & \cellcolor{macrotint}\underline{26.95} & 86.20 & \underline{70.00} & 53.86 & 6.67 & 20.00 & \textbf{23.33} & \cellcolor{macrotint}43.34\\
\rowcolor{spotrow}
4 & \textbf{69.05} & \textbf{41.88} & \textbf{33.53} & \underline{2.92} & 9.58 & 7.50 & \cellcolor{macrotint}\textbf{27.41} & 87.20 & \textbf{72.50} & 55.19 & \textbf{11.67} & 23.33 & \textbf{23.33} & \cellcolor{macrotint}\textbf{45.54}\\
8 & 68.63 & 35.94 & \underline{33.44} & 1.67 & \underline{10.42} & \underline{7.92} & \cellcolor{macrotint}26.33 & \textbf{88.40} & \underline{70.00} & \textbf{56.23} & 5.00 & \textbf{30.00} & 16.67 & \cellcolor{macrotint}44.38\\
16 & \underline{69.03} & 37.19 & 32.90 & 2.71 & 10.00 & 7.50 & \cellcolor{macrotint}26.55 & \underline{87.60} & \underline{70.00} & \underline{55.93} & \underline{10.00} & 20.00 & \textbf{23.33} & \cellcolor{macrotint}44.48\\
\bottomrule
\end{tabular*}
\endgroup
\end{table*}
}

\subsection{Additional Visual Reasoning Results}
\cl{The supplementary 1B experiment uses InternVL3.5-1B-Instruct as the student with the same fixed InternVL3.5-8B teacher \cite{wang2025internvl3}, Geometry3K \cite{lu2021inter} training setup, and single-sample evaluation protocol as in \autoref{sec:visual_reasoning}. \autoref{tab:visual_reasoning_1b} reports the final Base, Vanilla OPD, and \name{} results on MathVista \cite{lu2024mathvista}, MathVerse \cite{zhang2024mathverse}, and DynaMath \cite{zou2025dynamath}.}

\begin{table}[!htbp]
\centering\footnotesize
\caption{\cl{\textbf{Visual reasoning with a 1B student.} Single-sample accuracy (\%) of InternVL3.5-1B-Instruct on three visual reasoning benchmarks. Gain denotes the improvement over vanilla OPD in percentage points.}}
\label{tab:visual_reasoning_1b}
\begingroup
\setlength{\tabcolsep}{3pt}
\renewcommand{\arraystretch}{0.95}
\setlength{\aboverulesep}{1pt}
\setlength{\belowrulesep}{1pt}
\begin{tabular*}{\columnwidth}{@{\extracolsep{\fill}}lrrr@{}}
\toprule
Method
& \shortstack{MathVista\\MINI$\uparrow$}
& \shortstack{MathVerse\\Vision-only$\uparrow$}
& \shortstack{DynaMath\\Worst case$\uparrow$} \\
\midrule
Base & 44.00 & 2.03 & 2.40 \\
\rowcolor{gray!10}
Vanilla OPD & 48.00 & 2.92 & 2.59 \\
\rowcolor{spotrow}
\textbf{SCOUT-OPD} & \textbf{48.60} & \textbf{3.05} & \textbf{3.19} \\
\midrule
Gain (pp) & +0.60 & +0.13 & +0.60 \\
\bottomrule
\end{tabular*}
\endgroup
\end{table}

\AppendixTargetResults
\AppendixBudgetResults
\begin{table*}[!tp]
\centering
\caption{\cl{\textbf{Per-benchmark continuation-count ablation at 1.7B (\%).} Detailed six-benchmark breakdown of \autoref{tab: Continuation-count sensitivity at 1.7B summary}, varying student continuations per candidate $n$ under Q2 selection and risk-constrained correction ($M=4$, $K=4$), with estimated compute ($10^8$ GFLOPs). Bold indicates the best performance and underline indicates the second-best (including ties). {\footnotesize $^{\dagger}$OPD accuracy is taken from \autoref{tab: Main results on six mathematical reasoning benchmarks across three student scales}.}}}
\label{tab: Continuation-count sensitivity at 1.7B detailed}
\begingroup
\SpotTableFont
\setlength{\tabcolsep}{0.7pt}
\renewcommand{\arraystretch}{1.08}
\begin{tabular*}{\textwidth}{@{\extracolsep{\fill}}l rrrrrr >{\columncolor{macrotint}}r @ {\hspace{5pt}} rrrrrr >{\columncolor{macrotint}}r @ {\hspace{5pt}} r @{}}
\toprule
\multirow{2}{*}{\textbf{Continuations ($n$)}} & \multicolumn{7}{c}{\textbf{Avg@8 (\%)}} & \multicolumn{7}{c}{\textbf{Pass@8 (\%)}} & \multicolumn{1}{c}{\multirow{2}{*}{\shortstack{\textbf{GFLOPs}$\downarrow$\\($\times10^8$)}}}\\
\cmidrule(lr){2-8}\cmidrule(lr){9-15}
 & \shortstack{MATH\\500} & AMC23 & Olympiad & HMMT60 & AIME24 & AIME25 & Macro-6 & \shortstack{MATH\\500} & AMC23 & Olympiad & HMMT60 & AIME24 & AIME25 & Macro-6 & \\
\midrule
\rowcolor{gray!10}
OPD$^{\dagger}$ & 67.76 & 39.06 & 30.09 & \underline{2.50} & 8.33 & 6.25 & \cellcolor{macrotint}25.67 & 84.80 & \underline{70.00} & 51.56 & 5.00 & 20.00 & 16.67 & \cellcolor{macrotint}41.34 & \textbf{7.91}\\
\midrule
2 & \underline{69.00} & 39.06 & 32.90 & 2.29 & 10.00 & \underline{7.50} & \cellcolor{macrotint}26.79 & \underline{88.00} & \underline{70.00} & \textbf{56.82} & 5.00 & \underline{23.33} & \textbf{23.33} & \cellcolor{macrotint}44.42 & \underline{8.07}\\
\rowcolor{spotrow}
4 & \textbf{69.05} & \underline{41.88} & \underline{33.53} & \textbf{2.92} & 9.58 & \underline{7.50} & \cellcolor{macrotint}\underline{27.41} & 87.20 & \textbf{72.50} & 55.19 & \textbf{11.67} & \underline{23.33} & \textbf{23.33} & \cellcolor{macrotint}\textbf{45.54} & 8.22\\
8 & \underline{69.00} & 39.06 & \textbf{33.55} & \textbf{2.92} & \underline{10.83} & 7.08 & \cellcolor{macrotint}27.07 & 87.40 & \textbf{72.50} & 55.93 & 8.33 & \underline{23.33} & 16.67 & \cellcolor{macrotint}44.03 & 8.63\\
16 & 68.75 & \textbf{42.50} & 33.48 & \underline{2.50} & 9.58 & \textbf{7.92} & \cellcolor{macrotint}\textbf{27.45} & 87.80 & \textbf{72.50} & 55.19 & 8.33 & \underline{23.33} & \underline{20.00} & \cellcolor{macrotint}44.53 & 9.31\\
32 & 68.58 & 36.56 & 32.73 & \underline{2.50} & \textbf{11.25} & 5.83 & \cellcolor{macrotint}26.24 & \textbf{88.20} & \textbf{72.50} & \underline{56.08} & \underline{10.00} & \textbf{26.67} & 16.67 & \cellcolor{macrotint}\underline{45.02} & 10.63\\
\bottomrule
\end{tabular*}
\endgroup
\end{table*}

\begin{table*}[!tp]
\noindent\begin{minipage}{\textwidth}
\centering
\captionof{table}{\cl{\textbf{Risk-budget ($\epsilon$) sensitivity at 1.7B (\%).} Six-benchmark performance as the local risk budget $\epsilon$ varies under Q2 selection and risk-constrained correction ($M=4$, $K=4$, $n=4$). Bold indicates the best performance and underline indicates the second-best (including ties). {\footnotesize $^{\dagger}$OPD accuracy is taken from \autoref{tab: Main results on six mathematical reasoning benchmarks across three student scales}.}}}
\label{tab:epsilon_sensitivity}
\vspace{4pt}
\begingroup
\SpotTableFont
\setlength{\tabcolsep}{1.05pt}
\renewcommand{\arraystretch}{1.08}
\begin{tabular*}{\textwidth}{@{\extracolsep{\fill}}l rrrrrr >{\columncolor{macrotint}}r @ {\hspace{5pt}} rrrrrr >{\columncolor{macrotint}}r @{}}
\toprule
\multirow{2}{*}{\textbf{Risk budget $\epsilon$}} & \multicolumn{7}{c}{\textbf{Avg@8 (\%)}} & \multicolumn{7}{c}{\textbf{Pass@8 (\%)}}\\
\cmidrule(lr){2-8}\cmidrule(lr){9-15}
 & \shortstack{MATH\\500} & AMC23 & Olympiad & HMMT60 & AIME24 & AIME25 & Macro-6 & \shortstack{MATH\\500} & AMC23 & Olympiad & HMMT60 & AIME24 & AIME25 & Macro-6\\
\midrule
\rowcolor{gray!10}
OPD$^{\dagger}$ & 67.76 & 39.06 & 30.09 & 2.50 & 8.33 & 6.25 & \cellcolor{macrotint}25.67 & 84.80 & \underline{70.00} & 51.56 & 5.00 & 20.00 & 16.67 & \cellcolor{macrotint}41.34\\
\midrule
0.0125 & \underline{68.63} & 37.19 & \textbf{33.59} & 2.50 & \underline{10.83} & 5.42 & \cellcolor{macrotint}26.36 & 87.00 & 67.50 & \textbf{56.68} & \underline{8.33} & \underline{23.33} & 16.67 & \cellcolor{macrotint}43.25\\
0.025 & 68.58 & \underline{39.69} & 33.03 & 2.29 & \textbf{11.25} & \underline{6.67} & \cellcolor{macrotint}\underline{26.92} & \textbf{88.20} & \underline{70.00} & \underline{55.34} & 6.67 & \textbf{26.67} & 16.67 & \cellcolor{macrotint}43.92\\
\rowcolor{spotrow}
0.05 (default) & \textbf{69.05} & \textbf{41.88} & \underline{33.53} & \textbf{2.92} & 9.58 & \textbf{7.50} & \cellcolor{macrotint}\textbf{27.41} & \underline{87.20} & \textbf{72.50} & 55.19 & \textbf{11.67} & \underline{23.33} & \textbf{23.33} & \cellcolor{macrotint}\textbf{45.54}\\
0.1 & 68.58 & 36.25 & 33.36 & \underline{2.71} & \textbf{11.25} & \textbf{7.50} & \cellcolor{macrotint}26.61 & \textbf{88.20} & \underline{70.00} & \underline{55.34} & \textbf{11.67} & \textbf{26.67} & \underline{20.00} & \cellcolor{macrotint}\underline{45.31}\\
\bottomrule
\end{tabular*}
\endgroup
\end{minipage}
\par
\end{table*}

\subsection{Detailed Per-Benchmark Ablations}
\label{app:target_results}
\label{app:budget_results}
\label{app:rollout_count_results}
\label{app:epsilon_sensitivity}

\cl{\noindent\textbf{Target correction.} \autoref{tab: Detailed target-correction results at 1.7B} expands \autoref{tab: Target correction} into six benchmark-level Avg@8 and Pass@8 scores. Risk attains the highest macro scores, although not on every benchmark: TV-only is higher on OlympiadBench and AIME24 Pass@8, and Fixed on MATH500 and AMC23 Pass@8.}

\cl{\noindent\textbf{Scouting budget.} \autoref{tab: Detailed probe-budget results at 1.7B} expands \autoref{tab: Scout budget}. Selecting even a single prefix per batch ($M=1$) already improves macro accuracy over OPD, while $M=4$ gives the highest macro Avg@8 and Pass@8 among the evaluated budgets. Larger budgets can improve individual benchmarks without raising the aggregate: $M=8$ attains the highest MATH500 Pass@8 and AIME24 Pass@8, but lower macro scores than $M=4$.}

\cl{\noindent\textbf{Continuation count.} \autoref{tab: Continuation-count sensitivity at 1.7B detailed} compares $n\in\{2,4,8,16,32\}$ student continuations per candidate with $M=K=4$ (at most 32, 64, 128, 256, and 512 scouting continuations per update) and all other hyperparameters fixed at their defaults. The $n=16$ setting attains the highest macro Avg@8 of 27.45\%, only 0.04 percentage points above $n=4$, whereas $n=4$ attains the highest macro Pass@8 of 45.54\%. Increasing $n$ beyond 4 therefore adds compute without consistent accuracy gains.}

\cl{\noindent\textbf{Risk-budget sensitivity.} \autoref{tab:epsilon_sensitivity} reports the six-benchmark results for $\epsilon\in\{0.0125,0.025,0.05,0.1\}$. The default $\epsilon=0.05$ achieves the highest macro Avg@8 and Pass@8 across the tested budgets.}

\begin{table*}[!tp]
\centering
\caption{\cl{\textbf{Three independent 1.7B SCOUT-OPD runs across random seeds (\%).} Per-benchmark performance of three independent 1.7B runs ($M=K=n=4$) averaging $27.17\pm0.22\%$ Macro-6 Avg@8 and $45.72\pm0.72\%$ Pass@8 (sample standard deviation). Bold indicates the best performance and underline indicates the second-best (including ties). {\footnotesize $^{\dagger}$OPD accuracy is taken from \autoref{tab: Main results on six mathematical reasoning benchmarks across three student scales}.}}}
\label{tab: Three recorded 1.7B runs with an OPD reference on six mathematical reasoning benchmarks}
\begingroup
\SpotTableFont
\setlength{\tabcolsep}{1.05pt}
\renewcommand{\arraystretch}{1.08}
\begin{tabular*}{\textwidth}{@{\extracolsep{\fill}}l rrrrrr >{\columncolor{macrotint}}r @ {\hspace{5pt}} rrrrrr >{\columncolor{macrotint}}r @{}}
\toprule
\multirow{2}{*}{\textbf{Method (Seed)}} & \multicolumn{7}{c}{\textbf{Avg@8 (\%)}} & \multicolumn{7}{c}{\textbf{Pass@8 (\%)}}\\
\cmidrule(lr){2-8}\cmidrule(lr){9-15}
 & \shortstack{MATH\\500} & AMC23 & Olympiad & HMMT60 & AIME24 & AIME25 & Macro-6 & \shortstack{MATH\\500} & AMC23 & Olympiad & HMMT60 & AIME24 & AIME25 & Macro-6\\
\midrule
\rowcolor{gray!10}
OPD$^{\dagger}$ & 67.76 & \underline{39.06} & 30.09 & 2.50 & 8.33 & 6.25 & \cellcolor{macrotint}25.67 & 84.80 & 70.00 & 51.56 & 5.00 & 20.00 & \underline{16.67} & \cellcolor{macrotint}41.34\\
\midrule
\rowcolor{spotrow}
SCOUT-OPD (17) & \underline{69.05} & \textbf{41.88} & \textbf{33.53} & \underline{2.92} & 9.58 & 7.50 & \cellcolor{macrotint}\textbf{27.41} & \underline{87.20} & \underline{72.50} & \underline{55.19} & \textbf{11.67} & \underline{23.33} & \textbf{23.33} & \cellcolor{macrotint}\underline{45.54}\\
SCOUT-OPD (29) & 68.55 & 38.13 & \underline{33.25} & 2.29 & \textbf{11.25} & \underline{8.33} & \cellcolor{macrotint}26.97 & \underline{87.20} & 67.50 & \textbf{55.93} & \underline{6.67} & \textbf{30.00} & \textbf{23.33} & \cellcolor{macrotint}45.11\\
SCOUT-OPD (42) & \textbf{69.13} & \underline{39.06} & 32.47 & \textbf{3.33} & \underline{10.00} & \textbf{8.75} & \cellcolor{macrotint}\underline{27.12} & \textbf{88.60} & \textbf{77.50} & 54.60 & \textbf{11.67} & \underline{23.33} & \textbf{23.33} & \cellcolor{macrotint}\textbf{46.51}\\
\bottomrule
\end{tabular*}
\endgroup
\end{table*}

\begin{table*}[!tp]
\noindent\begin{minipage}{\textwidth}
\centering
\captionof{table}{\cl{\textbf{Controlled comparison with SPOT under Q2 prefix selection at 1.7B (\%).} Both SPOT+Q2 \cite{spot} and \name{} use the same batch-global Q2 prefix selector ($M=4$, $K=4$, $n=4$), isolating the effect of risk-constrained, mass-preserving sparse reverse-KL calibration. Bold indicates the best performance and underline indicates the second-best (including ties). {\footnotesize $^{\dagger}$OPD accuracy is taken from \autoref{tab: Main results on six mathematical reasoning benchmarks across three student scales}.}}}
\label{tab:spot_q2_repeat_comparison}
\vspace{4pt}
\begingroup
\SpotTableFont
\setlength{\tabcolsep}{1.05pt}
\renewcommand{\arraystretch}{1.08}
\begin{tabular*}{\textwidth}{@{\extracolsep{\fill}}l rrrrrr >{\columncolor{macrotint}}r @ {\hspace{5pt}} rrrrrr >{\columncolor{macrotint}}r @{}}
\toprule
\multirow{2}{*}{\textbf{Method}} & \multicolumn{7}{c}{\textbf{Avg@8 (\%)}} & \multicolumn{7}{c}{\textbf{Pass@8 (\%)}}\\
\cmidrule(lr){2-8}\cmidrule(lr){9-15}
 & \shortstack{MATH\\500} & AMC23 & Olympiad & HMMT60 & AIME24 & AIME25 & Macro-6 & \shortstack{MATH\\500} & AMC23 & Olympiad & HMMT60 & AIME24 & AIME25 & Macro-6\\
\midrule
\rowcolor{gray!10}
OPD$^{\dagger}$ & \underline{67.76} & 39.06 & 30.09 & 2.50 & \underline{8.33} & \underline{6.25} & \cellcolor{macrotint}25.67 & 84.80 & 70.00 & 51.56 & 5.00 & \underline{20.00} & \underline{16.67} & \cellcolor{macrotint}41.34\\
\midrule
SPOT+Q2 & 67.38 & \underline{40.63} & \underline{32.18} & \textbf{3.13} & \textbf{9.58} & 5.00 & \cellcolor{macrotint}\underline{26.31} & \underline{86.60} & \textbf{77.50} & \underline{54.45} & \underline{8.33} & \underline{20.00} & 13.33 & \cellcolor{macrotint}\underline{43.37}\\
\rowcolor{spotrow}
SCOUT-OPD (ours) & \textbf{69.05} & \textbf{41.88} & \textbf{33.53} & \underline{2.92} & \textbf{9.58} & \textbf{7.50} & \cellcolor{macrotint}\textbf{27.41} & \textbf{87.20} & \underline{72.50} & \textbf{55.19} & \textbf{11.67} & \textbf{23.33} & \textbf{23.33} & \cellcolor{macrotint}\textbf{45.54}\\
\bottomrule
\end{tabular*}
\endgroup
\end{minipage}
\par
\end{table*}
\begin{table*}[!tp]
\centering
\caption{\cl{\textbf{Local-protocol comparison at 1.7B (\%).} Six-benchmark results of KD, GRPO, OPD, EOPD, and \name{} trained and evaluated under the same local protocol (seed 17). Bold indicates the best performance and underline indicates the second-best (including ties).}}
\label{tab:local_protocol_comparison}
\begingroup
\SpotTableFont
\setlength{\tabcolsep}{1.05pt}
\renewcommand{\arraystretch}{1.08}
\begin{tabular*}{\textwidth}{@{\extracolsep{\fill}}l rrrrrr >{\columncolor{macrotint}}r @{\hspace{5pt}} rrrrrr >{\columncolor{macrotint}}r @{}}
\toprule
\multirow{2}{*}{\textbf{Method (Local)}} & \multicolumn{7}{c}{\textbf{Avg@8 (\%)}} & \multicolumn{7}{c}{\textbf{Pass@8 (\%)}}\\
\cmidrule(lr){2-8}\cmidrule(lr){9-15}
 & \shortstack{MATH\\500} & AMC23 & Olympiad & HMMT60 & AIME24 & AIME25 & Macro-6 & \shortstack{MATH\\500} & AMC23 & Olympiad & HMMT60 & AIME24 & AIME25 & Macro-6\\
\midrule
KD & 52.25 & 27.81 & 24.50 & 1.88 & 4.58 & 1.67 & \cellcolor{macrotint}18.78 & 83.80 & 62.50 & 51.48 & 5.00 & 13.33 & 6.67 & \cellcolor{macrotint}37.13\\
GRPO & 67.75 & \underline{40.31} & 23.11 & 1.04 & \textbf{10.42} & 5.00 & \cellcolor{macrotint}24.60 & 85.80 & \underline{65.00} & 50.30 & 6.67 & \textbf{26.67} & 10.00 & \cellcolor{macrotint}40.74\\
\rowcolor{gray!10}
OPD & 68.47 & 35.00 & 32.34 & \underline{2.50} & 8.33 & \textbf{7.50} & \cellcolor{macrotint}25.69 & 87.00 & \underline{65.00} & \textbf{55.34} & 5.00 & 20.00 & \underline{20.00} & \cellcolor{macrotint}42.06\\
EOPD & \textbf{69.18} & 37.81 & \underline{32.75} & \underline{2.50} & \textbf{10.42} & \underline{7.08} & \cellcolor{macrotint}\underline{26.62} & \textbf{88.20} & \underline{65.00} & \textbf{55.34} & \underline{8.33} & 20.00 & 16.67 & \cellcolor{macrotint}\underline{42.26}\\
\rowcolor{spotrow}
SCOUT-OPD & \underline{69.05} & \textbf{41.88} & \textbf{33.53} & \textbf{2.92} & \underline{9.58} & \textbf{7.50} & \cellcolor{macrotint}\textbf{27.41} & \underline{87.20} & \textbf{72.50} & \underline{55.19} & \textbf{11.67} & \underline{23.33} & \textbf{23.33} & \cellcolor{macrotint}\textbf{45.54}\\
\bottomrule
\end{tabular*}
\endgroup
\end{table*}

\subsection{Robustness and Controlled Comparison}
\label{app:repeated_runs}
\label{app:spot_q2_comparison}

\cl{\noindent\textbf{Random seeds.} \autoref{tab: Three recorded 1.7B runs with an OPD reference on six mathematical reasoning benchmarks} reports three independent 1.7B \name{} training runs across random seeds (17, 29, and 42) alongside the vanilla OPD reference. Across the three seeds, \name{} achieves $27.17\pm0.22\%$ Macro-6 Avg@8 (range 26.97\%--27.41\%) and $45.72\pm0.72\%$ Macro-6 Pass@8 (range 45.11\%--46.51\%), with every seed above vanilla OPD (25.67\% Avg@8 and 41.34\% Pass@8).}

\cl{\noindent\textbf{Controlled comparison with SPOT+Q2.} \autoref{tab:spot_q2_repeat_comparison} compares SPOT+Q2 \cite{spot} with vanilla OPD and \name{} under the same batch-global Q2 selector ($M=K=n=4$). SPOT+Q2 attains 26.31\% Macro-6 Avg@8 and 43.37\% Macro-6 Pass@8, whereas \name{} attains 27.41\% and 45.54\%. With the selector fixed, the remaining gaps of 1.10 and 2.17 pp are attributable to the risk-constrained, mass-preserving reverse-KL calibration.}

\cl{\noindent\textbf{Local-protocol comparison.} \autoref{tab:local_protocol_comparison} reports 1.7B KD, GRPO, OPD, and EOPD re-trained and evaluated under our local protocol alongside \name{}. Local OPD (25.69\% Avg@8, 42.06\% Pass@8) and EOPD (26.62\%, 42.26\%) closely match the literature figures, and \name{} (27.41\%, 45.54\%) remains ahead of both by 0.79--1.72 pp in Avg@8 and 3.28--3.48 pp in Pass@8.}

\begin{figure*}[!tp]
\centering
\includegraphics[width=0.95\textwidth]{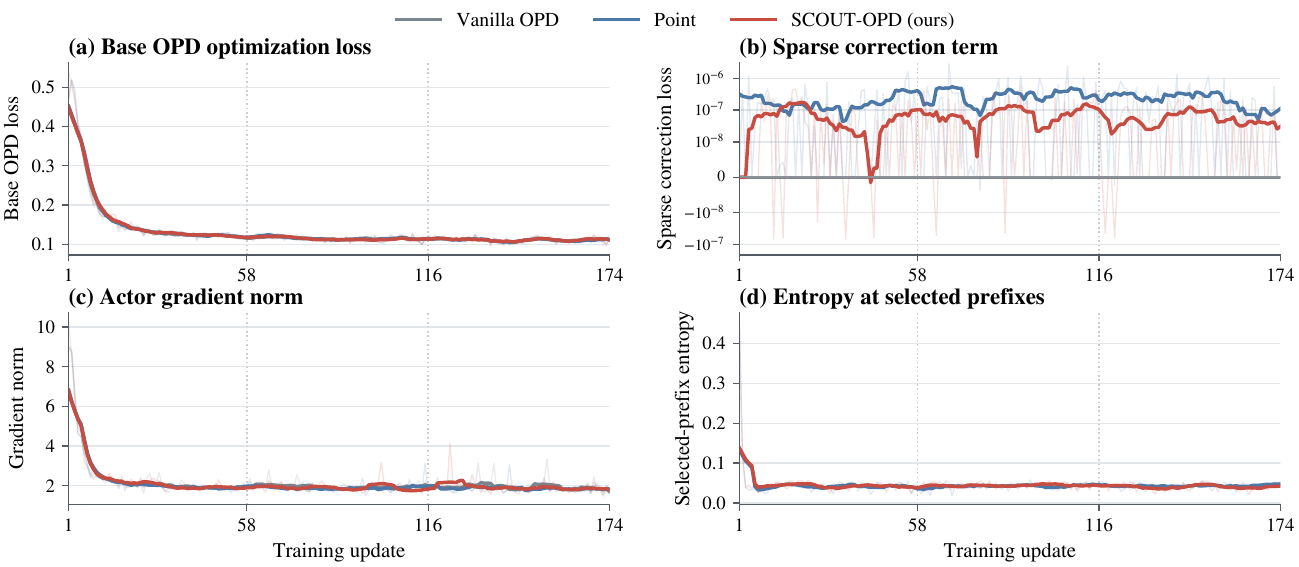}
\caption{\cl{\textbf{Training dynamics at 1.7B.} (a) Base OPD reverse-KL surrogate loss, (b) sparse target-correction loss (symmetric log scale), (c) actor gradient norm, and (d) student entropy at selected prefixes over 174 updates (raw values and 9-update moving averages; vertical lines mark epoch boundaries at updates 58 and 116). \name{} closely tracks vanilla OPD's optimization trajectory\cl{, and its sparse correction term remains small.}}}
\label{fig:app_training_dynamics}
\end{figure*}

\begin{figure*}[!tp]
\centering
\includegraphics[width=0.95\textwidth]{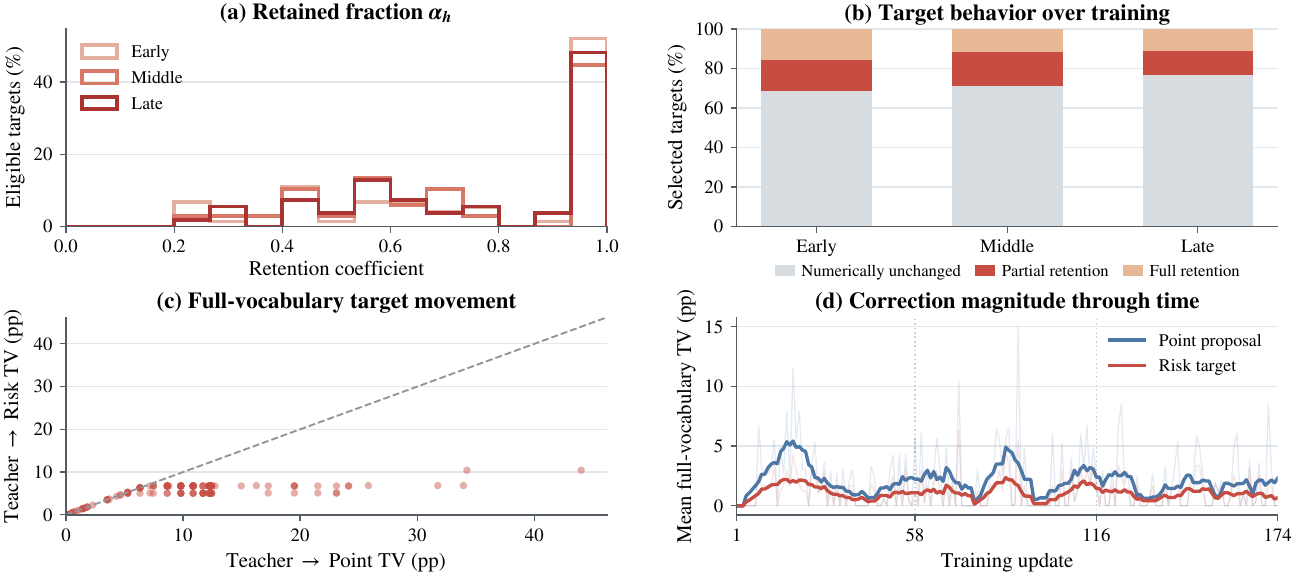}
\caption{\cl{\textbf{Risk-constrained retention and target movement at 1.7B.} Analysis over the 696 prefixes selected during \name{} training. (a) Retention factor $\alpha_h$ on prefixes with non-trivial Point proposals ($\mathrm{TV}>10^{-8}$) across training stages. (b) Share of unchanged, partially retained, and fully retained targets per stage. (c) Full-vocabulary TV shift ($\mu_h\mathrm{TV}$) from Teacher to Point versus Teacher to Risk (dashed line: identity). (d) Mean full-vocabulary TV shift per update (raw and 9-update moving averages). \cl{Risk control shrinks large Point shifts and leaves small ones largely unchanged.}}}
\label{fig:app_correction_strength}
\end{figure*}

\subsection{Training Dynamics and Correction Strength}
\label{app:training_dynamics}
\label{app:correction_strength}

\cl{\noindent\textbf{Training dynamics.} \autoref{fig:app_training_dynamics} compares the 1.7B \name{}, Point, and vanilla OPD training traces over 174 updates. Base OPD surrogate loss and actor gradient norm decrease closely in tandem across all three runs, while Point and \name{} add a small sparse correction term whose logged batch-average magnitude ($10^{-8}$--$10^{-7}$) reflects normalization by the full-batch valid token count $Z$ in \autoref{eq:total_loss}. The entropy panel tracks only the selected high-entropy Q2 prefixes rather than all response tokens.}

\cl{\noindent\textbf{Retained correction strength.} \autoref{fig:app_correction_strength} examines how the risk constraint in \autoref{eq:retention} modulates the Point proposal during \name{} training. Across prefixes with non-trivial proposals, the retention coefficient $\alpha_h$ adapts to continuation uncertainty, keeping applied full-vocabulary probability movement well below the unclipped Point shift and complementing \autoref{tab: Target correction}. Targets remain unchanged when all four candidates have equal empirical success ($d=0$), so no correction is applied where scouting does not discriminate between candidates.}

\section{Extended Case Study}
\label{app:G_extended_case}
\label{app:extended_case}

\cl{We present two detailed examples of outcome-guided target correction recorded during 1.7B \name{} training.}

\subsection{Case 1: Seating Arrangement}
\label{app:case_prefix}
\label{app:case_seating}
The first case expands the example in \autoref{fig:s051_cases} \cl{(from MATH training). The reference answer is $58$ (valid row sizes $x \in \{16, 18, 24\}$).}

\begin{appendixpanel}{Case 1: Complete Input Prompt}
\noindent\textbf{\texttt{user}}\\
Tom's graduating class has 288 students. At the graduation ceremony, the students will sit in rows with the same number of students in each row. If there must be at least 10 rows and at least 15 students in each row, then there can be $x$ students in each row. What is the sum of all possible values of $x$? Let's think step by step and output the final answer within \texttt{\textbackslash boxed\{\}}.\\[3pt]
\noindent\textbf{\texttt{assistant}}\\
\texttt{\textless think\textgreater}\\
\texttt{\textless /think\textgreater}
\end{appendixpanel}

\apxkeep{6\baselineskip}
\begin{appendixpanel}{Case 1: Complete Response Prefix}
We are given the following information:\par
\smallskip
\noindent\textbullet\ Total number of students: \textbf{288}\par
\noindent\textbullet\ Number of rows: \textbf{at least 10}\par
\noindent\textbullet\ Number of students per row: \textbf{at least 15}\par
\noindent\textbullet\ We want to find all possible values of $x$ (number of students per row) that satisfy these conditions, and then find the \textbf{sum of all such possible values}.\par
\smallskip
\par\smallskip\hrule\smallskip
\noindent\textbf{Step 1: Understand the constraints}\par
\smallskip
We are looking for the number of students in each row (denoted as $x$) such that:\par
\smallskip
\noindent\textbullet\ $x$ divides 288 (because the students are
\end{appendixpanel}

The four teacher candidates, in rank order, are \texttt{evenly}, \texttt{seated}, \texttt{split}, and \texttt{divided} (each with its leading space).

\apxkeep{8\baselineskip}
\begin{appendixpanel}{Case 1: All 16 Scouting Outcomes}
\small In each line, continuations are ordered 1--4; P denotes a verifier pass and F a failure.\par\smallskip
\noindent\textbf{\texttt{evenly}:}\ $789$ (F); $58$ (P); $101$ (F); $34$ (F).\par\smallskip
\noindent\textbf{\texttt{seated}:}\ $58$ (P); $58$ (P); $58$ (P); $42$ (F).\par\smallskip
\noindent\textbf{\texttt{split}:}\ $73$ (F); $58$ (P); $774$ (F); $58$ (P).\par\smallskip
\noindent\textbf{\texttt{divided}:}\ $58$ (P); $42$ (F); $101$ (F); $58$ (P).
\end{appendixpanel}

All 16 continuations terminate normally with parseable final answers, yielding success counts $(1,3,2,2)$ out of four and empirical rates $\widehat Q=(0.25,0.75,0.50,0.50)$.

\apxkeep{11\baselineskip}
\begin{appendixpanel}{Case 1: Teacher--Point--Risk Target Probabilities}
\begingroup\raggedright Full-vocabulary probabilities in candidate order (\texttt{evenly}, \texttt{seated}, \texttt{split}, \texttt{divided}):
\begin{align*}
\text{Teacher}:&\quad (30.18,\;23.51,\;12.58,\;11.10)\%,\\
\text{Point}:&\quad (17.54,\;37.13,\;12.06,\;10.64)\%,\\
\text{Risk}:&\quad (26.52,\;27.45,\;12.43,\;10.97)\%.
\end{align*}
\endgroup
\end{appendixpanel}

\cl{The full Point shift has worst-case candidate-normalized utility $g_h(d)\approx-0.173$. Enforcing $\epsilon=0.05$ yields $\alpha_h\approx0.289$ ($g_h(\alpha_h d)=-0.05$), preserving the exact candidate mass $\mu_h$ and leaving the remaining $22.63\%$ outside mass unchanged. Risk calibration raises the target probability of \texttt{seated} from $23.51\%$ to $27.45\%$ and lowers \texttt{evenly} from $30.18\%$ to $26.52\%$, reversing their ranking.}

\cl{\noindent\textbf{Contrasting continuations.} Across the failed branches after the teacher-preferred token \texttt{evenly}, the student repeatedly mishandles the divisor filter (for example, continuation~3 lists all 18 divisors of $288$ correctly via $288=2^5\times 3^2$, but then mistakenly includes the boundary endpoints $15$ and $28$ when filtering $[15,28]$, summing $15+16+18+24+28=101$, while other failed continuations return $789$ or omit $24$ to return $34$). In contrast, three of four continuations after \texttt{seated} correctly identify the valid divisors $\{16,18,24\}$, verify that each yields at least $10$ rows ($18$, $16$, and $12$ rows), and sum them to the correct answer $58$.}

\subsection{Case 2: Polynomial Remainder}
\label{app:case_polynomial}
The second example \cl{is another case from MATH training.} The reference answer is $1-100(x+1)+4950(x+1)^2$, equivalently $4950x^2+9800x+4851$.

\begin{appendixpanel}{Case 2: Complete Input Prompt}
\noindent\textbf{\texttt{user}}\\
Find the remainder when $x^{100}$ is divided by $(x + 1)^3$. Let's think step by step and output the final answer within \texttt{\textbackslash boxed\{\}}.\\[3pt]
\noindent\textbf{\texttt{assistant}}\\
\texttt{\textless think\textgreater}\\
\texttt{\textless /think\textgreater}
\end{appendixpanel}

\apxkeep{8\baselineskip}
\begin{appendixpanel}{Case 2: Selected Prefix Excerpt}
The student first states the polynomial division form $x^{100}=Q(x)(x+1)^3+R(x)$ with $\deg R < 3$, explores expanding $x^{100}$ around $x=-1$ via the binomial theorem, and reaches the intervention boundary:\par\smallskip
\noindent\textit{``\dots Let's proceed with Taylor series expansion and''}
\end{appendixpanel}

The teacher's top-4 candidates are \texttt{use}, \texttt{remainder}, \texttt{**}, and \texttt{evaluate} (each with its leading space).

\apxkeep{16\baselineskip}
\begin{appendixpanel}{Case 2: All 16 Scouting Outcomes}
\small In each line, continuations are ordered 1--4; P denotes a verifier pass and F a failure.\par\smallskip
\noindent\textbf{\texttt{use}:}\ $1$ (F); $2x^2 + 140x + 101$ (F); $1$ (F); $1$ (F).\par\smallskip
\noindent\textbf{\texttt{remainder}:}\ $4950x^2 + 10000x + 5050$ (F); $4950x^2 + 9800x + 4851$ (P); $x^2 + x + 1$ (F); $4950x^2 + 9800x + 4850$ (F).\par\smallskip
\noindent\textbf{\texttt{**}:}\ $4950x^2 + 9800x + 4851$ (P); $1$ (F); \textit{unparseable, length cap} (F); $x^2 - 495000x + 4950$ (F).\par\smallskip
\noindent\textbf{\texttt{evaluate}:}\ $4950x^2 + 9800x + 4851$ (P); $4950(x + 1)^2 - 100(x + 1) + 1$ (P); $4950x^2 + 9800x + 4951$ (F); $4950x^2 + 9900x + 4951$ (F).
\end{appendixpanel}

The success counts are $(0,1,1,2)$ out of four, giving $\widehat Q=(0.00,0.25,0.25,0.50)$. Candidate~3, continuation~3 hits the response length cap without a parseable final answer and is counted as a failure.

\apxkeep{11\baselineskip}
\begin{appendixpanel}{Case 2: Teacher--Point--Risk Target Probabilities}
\begingroup\raggedright Full-vocabulary probabilities in candidate order (\texttt{use}, \texttt{remainder}, \texttt{**}, \texttt{evaluate}):
\begin{align*}
\text{Teacher}:&\quad (13.35,\;11.78,\;11.78,\;10.40)\%,\\
\text{Point}:&\quad (7.85,\;11.42,\;11.42,\;16.62)\%,\\
\text{Risk}:&\quad (10.63,\;11.60,\;11.60,\;13.47)\%.
\end{align*}
\endgroup
\end{appendixpanel}

\cl{The full Point shift has worst-case utility $g_h(d)\approx-0.101$, so $\epsilon=0.05$ yields $\alpha_h\approx0.494$ ($g_h(\alpha_h d)=-0.05$), preserving the $52.70\%$ teacher mass outside the four candidates. The calibrated probability of \texttt{evaluate} increases from $10.40\%$ to $13.47\%$, surpassing \texttt{use} ($13.35\%\to10.63\%$), while the two middle candidates decrease slightly.}

\cl{\noindent\textbf{Contrasting continuations.} Following the teacher's top token \texttt{use}, the student repeatedly collapses an invalid binomial cancellation to $x^{100}=\binom{100}{0}x^0=1$ and outputs the wrong remainder $1$ in three of four rollouts. Following \texttt{evaluate}, the student instead evaluates the Taylor expansion around $x=-1$, computing the degree-0, 1, and 2 terms $\binom{100}{0}(-1)^{100}=1$, $\binom{100}{1}(-1)^{99}=-100$, and $\binom{100}{2}(-1)^{98}=4950$ to reach $4950(x+1)^2-100(x+1)+1$. Because the verifier checks only final-answer equivalence, some intermediate expressions in the prefix and in passing continuations are imprecise.}
\FloatBarrier
\endgroup

\end{document}